\documentclass[10pt,twocolumn,letterpaper]{article}

\usepackage[T1]{fontenc}
\usepackage[pagenumbers]{cvpr}

\usepackage{cuted} 

\usepackage{currfile} 

\usepackage{caption} 
\newcommand{\TODO}[1]{}

\usepackage{tabularx,array}
\usepackage{adjustbox}
\usepackage{colortbl}
\usepackage{placeins}
\usepackage{stfloats}
\usepackage{needspace}
\usepackage{float}
\usepackage[breakable]{tcolorbox}
\definecolor{gain}{RGB}{0,119,102}
\definecolor{loss}{RGB}{176,67,52}
\newtcolorbox{promptbox}[1]{%
  breakable,
  colback=black!2,
  colframe=black!85,
  colbacktitle=black!85,
  coltitle=white,
  fonttitle=\bfseries\footnotesize,
  title={#1},
  boxrule=0.45pt,
  arc=0pt,
  grow to left by=-0.9pt,
  grow to right by=-0.9pt,
  left=5.5pt,
  right=5.5pt,
  top=3pt,
  bottom=3pt,
  toptitle=2.5pt,
  bottomtitle=2.5pt,
  before skip=7pt,
  after skip=6pt,
  fontupper=\footnotesize\ttfamily,
  before upper={\parindent=0pt\parskip=0.42em\raggedright},
  lines before break=1%
}

\definecolor{cvprblue}{rgb}{0.21,0.49,0.74}
\usepackage[pagebackref,breaklinks,colorlinks,allcolors=cvprblue]{hyperref}

\def\confName{CVPR}
\def\confYear{2027}

\title{ShotPath: Evaluating and Improving Photographic Guidance with Before-After Image Pairs}

\author{
Tian Qiu \qquad Hui Liu \qquad Kecheng Chen \qquad Haoliang Li\\
City University of Hong Kong
}

\begin{document}
\maketitle
\begin{strip}
\centering
\includegraphics[width=\linewidth]{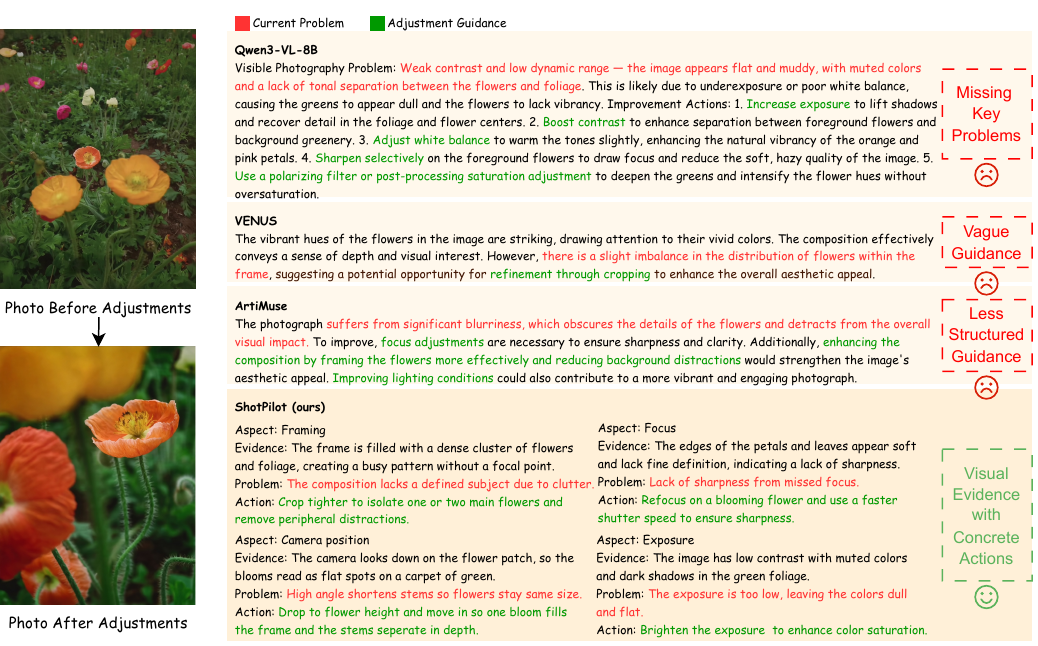}
\captionsetup{hypcap=false}
\captionof{figure}{Comparison of ShotPilot (ours), Qwen3-VL-8B (a general MLLM), VENUS, and ArtiMuse (aesthetic-oriented MLLMs) on open-ended photographic guidance. Given the same before image (top left), the expert-improved after image (bottom left) is shown only to the reader. The four MLLMs generate photographic guidance for the before image. Qwen3-VL-8B focuses on tone and exposure, missing key problems such as the composition and viewpoint changes. VENUS offers only a general cropping suggestion, leaving the guidance vague. ArtiMuse bundles its points into one undifferentiated paragraph and gives less structured guidance. ShotPilot connects visible evidence, photographic problems, and concrete actions. Red highlights current problems, and green highlights adjustment guidance.}
\label{fig:5}
\captionsetup{hypcap=true}
\end{strip}
\begin{abstract}
Open-ended photographic guidance requires models to identify problems in a target image and provide actionable advice for improvement. Existing approaches use target image-advice pairs, collected from photography websites or distilled from stronger models, for training and evaluation. However, these text references often omit valid advice or provide vague, insufficiently actionable guidance, limiting both supervision and evaluation. We address these limitations using before-after image pairs from professional photographic tutorials, in which each target image (before) is paired with an expert-improved version (after), providing visual evidence of actionable changes. We introduce ShotPath-Bench, comprising 1,000 real-world before-after pairs across four scene categories, to evaluate whether generated guidance aligns with the actual affected objects and adjustment directions. We further propose ShotPilot, a two-stage framework that first uses Evidence-Problem-Action (EPA) supervision to teach the model foundational photographic knowledge, and then applies Pair-Grounded Preference Construction (PGPC) to derive preferences from a separate set of before-after pairs collected for training, thereby improving the correctness and coverage of guidance through preference alignment optimization. Experiments on ShotPath-Bench and existing benchmarks show that ShotPilot outperforms comparably sized models and consistently improves over its base models across four model families at both the 4B and 8B scales.

\end{abstract}

\section{Introduction}

Open-ended aesthetic perception has evolved from aesthetic critique generation, which describes a photograph’s aesthetic qualities~\cite{ref12,ref14,ref15} and is further developed by AesExpert~\cite{ref5}, UNIAA~\cite{ref18}, PhotoEye~\cite{ref20}, and ArtiMuse~\cite{ref36}, toward open-ended photographic guidance~\cite{ref1,ref2}. Beyond identifying aesthetic deficiencies, such as weak subject emphasis or background clutter, photographic guidance requires actionable advice that specifies what to adjust, in which direction, and to what extent.

Existing approaches train and evaluate models on target image-advice pairs collected from photography websites~\cite{ref14,ref15,ref20} or distilled from stronger models~\cite{ref1,ref5,ref9}. Each pair consists of an image to be improved and a corresponding text guidance that identifies the problems and provides adjustments. During training, the model observes only the target image and is optimized to reproduce the text reference, while at evaluation time an LLM judge measures alignment between the generated guidance and this text reference~\cite{ref1}. Consequently, static text serves as both the supervision signal and the evaluation benchmark.

\begin{figure}[t]
\centering
\includegraphics[width=\columnwidth]{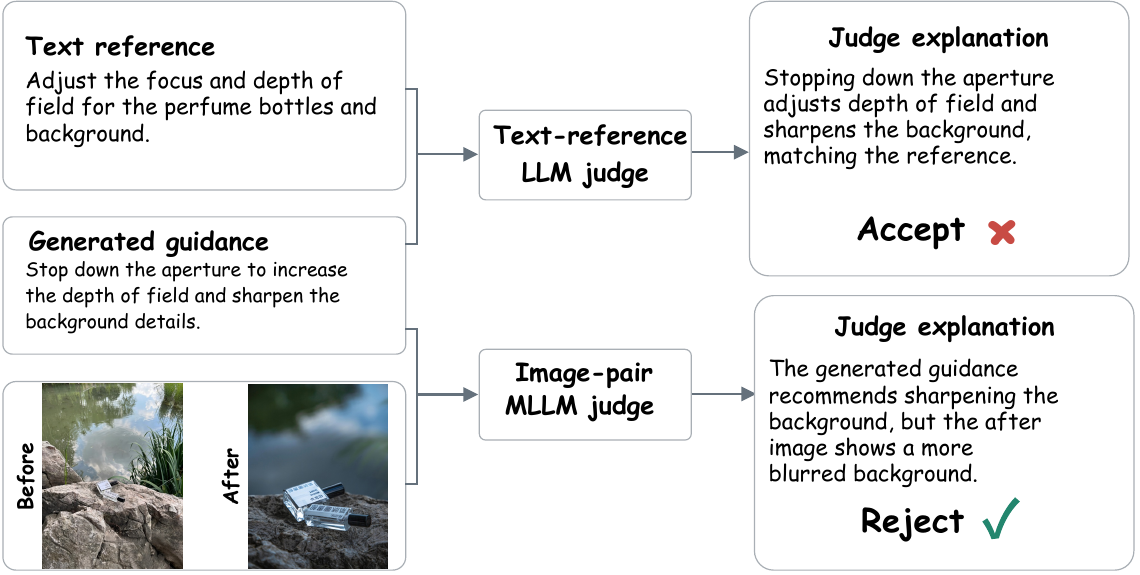}
\caption{Comparison of text-reference and image-pair evaluation on the same generated guidance. Text-reference evaluation uses the written text-reference to judge the guidance, while image-pair evaluation uses the target image (before) and the expert-improved version (after). When the text reference provides vague, insufficiently actionable guidance, text-reference evaluation fails by accepting the generated guidance, whereas the before-after image pair rejects the adjustment direction.}
\label{fig:1}
\end{figure}

However, relying on text references limits both supervision and evaluation for photographic guidance, as static text often fails to capture the full space of valid and actionable adjustments. First, a text reference covers only limited aspects of a scene and thus inevitably omits alternative or complementary guidance. For instance, if a reference only mentions ``tightening the composition'' while an aperture change is equally warranted, valid aperture guidance is falsely penalized during evaluation. Second, text references frequently lack operational specificity. As shown at the top of \cref{fig:1}, ``adjust the background focus and depth of field'' does not specify a direction, making it equally compatible with contradictory actions such as ``blur the background'' and ``sharpen the background''. As a result, models supervised with such references tend to produce vague, generic suggestions rather than precise, executable adjustments, while reference-based evaluation becomes unreliable because it often penalizes valid alternatives and fails to distinguish correct actions from contradictory ones.

To address these limitations, we introduce before-after image pairs from professional photographic tutorials as visual references. Each target image (before) is paired with an expert-improved version (after), explicitly capturing visible adjustments and their exact directions. During evaluation, an MLLM judge assesses each predicted action against both images by verifying the target objects, adjustment directions, specificity, and actionability. As shown in the bottom of \cref{fig:1}, image-pair evaluation reliably distinguishes correct adjustment directions and validates guidance that matches the recorded change, whereas text references fail due to ambiguous phrasing. Building on this paradigm, we introduce \textbf{ShotPath-Bench}, built from same-scene before-after pairs that are extracted and refined from professional photography tutorials and cross-reviewed by experts, yielding 1,000 real-world pairs across four scene categories.

Before-after image pairs also provide strong supervision signals for training. We further introduce \textbf{ShotPilot}, a two-stage framework linking open-ended guidance to verifiable visual improvements, as shown in Fig.~\ref{fig:5}. Existing MLLMs frequently overlook key issues like composition and viewpoint, provide vague guidance, or produce unstructured outputs in the same comparison. To address this, Stage~1 performs supervised fine-tuning under an \textbf{Evidence-Problem-Action (EPA)} formulation, enforcing that every actionable suggestion explicitly links visible evidence to a specific photographic problem. Stage~2 applies \textbf{Pair-Grounded Preference Construction (PGPC)} on a disjoint set of image pairs, comparing candidate responses against the before-after transitions and editing chosen outputs to derive high-quality preferences that improve guidance accuracy and coverage~\cite{ref8}. Across ShotPath-Bench and existing benchmarks~\cite{ref1}, ShotPilot surpasses comparably sized models with consistent gains across four model families at both 4B and 8B scales.

Our contributions are summarized as follows:

\begin{itemize}

\item We introduce ShotPath-Bench, the first benchmark for evaluating open-ended photographic guidance with before-after image pairs across four scene categories.

\item We propose ShotPilot, a two-stage framework that uses EPA supervision and PGPC to derive preferences from before-after pairs to improve the correctness and coverage of guidance.

\item Experiments on ShotPath-Bench and existing benchmarks~\cite{ref1} show that ShotPilot outperforms comparably sized models and improves over its base models across four model families at both the 4B and 8B scales.

\end{itemize}

\section{Related work}

\subsection{Aesthetic assessment and guidance}

Aesthetic assessment has traditionally been formulated as score prediction. AVA~\cite{ref10} and NIMA~\cite{ref11} predict an aesthetic score, and later networks rank photographs by aesthetic attributes~\cite{ref42}. More recently, critique generation describes these qualities in text form~\cite{ref12,ref15}, and aesthetic-oriented MLLMs such as AesExpert~\cite{ref5}, UNIAA~\cite{ref18}, PhotoEye~\cite{ref20}, and ArtiMuse~\cite{ref36} explain whether and why a photograph is aesthetically appealing, but these critiques do not provide actionable guidance. VENUS~\cite{ref1} extends the output to open-ended photographic guidance via supervision on text references, which often omit valid guidance and leave adjustment directions underspecified. In contrast, ShotPilot derives supervision directly from before-after image pairs, combining structured EPA grounding with pair-grounded preference optimization to ensure both guidance correctness and coverage.

\subsection{Evaluation of photographic guidance}

Evaluation against photographic guidance takes two main forms according to the task output. Structured outputs are compared with a predefined answer. Cropping benchmarks compare a predicted crop with an annotated crop by IoU~\cite{ref21,ref40,ref41,ref3,ref37,ref38,jia2022rethinking}. Viewpoint recommendation~\cite{ref4,ref22} and pose recommendation~\cite{ref9} can likewise be checked against camera parameters or human keypoints. In parallel, aesthetic understanding benchmarks evaluate photographic knowledge through question answering~\cite{ref19}. For open-ended photographic guidance, AesGuide~\cite{ref1} uses an LLM judge to compare generated guidance with a text reference on Completeness, Preciseness, and Relevance, following the same practice as MLLM judges on other multimodal tasks~\cite{ref6,ref25}. However, text-based evaluation misses valid actions omitted from the reference and can accept actions with opposite directions. By replacing text references with before-after image pairs, ShotPath-Bench anchors evaluation in actual photographic adjustments, providing a reliable benchmark for open-ended guidance.

\section{ShotPath-Bench}

We propose ShotPath-Bench to evaluate open-ended photographic guidance. It consists of 1,000 real-world before-after image pairs across four scene categories, namely architecture, human, street, and nature. Each pair consists of a target image (before) and an expert-improved version (after), enabling MLLM judges to evaluate guidance directly against visual changes. \cref{sec:data-collection} details the data curation pipeline, \cref{sec:eval_protocol} defines the evaluation protocol, and \cref{sec:evaluation-analysis} analyzes the reliability of image-pair evaluation.

\subsection{Data collection and annotation}
\label{sec:data-collection}

The video-based collection pipeline of AesFormer~\cite{ref43} extracts portrait same-scene before-after pairs from photography tutorials to construct AesRecon, but it fails to cover diverse real-world shooting needs. We address this limitation by expanding the domain to four major scene categories, namely human, architecture, street, and nature. Specifically, we curate 247 high-quality portrait pairs from AesRecon and collect an additional 2,910 pairs across all four scenes (primarily architecture, street, and nature, plus additional portrait tutorials) from 685 professional tutorials and first-person shooting videos.

Because raw video frames frequently contain distracting artifacts (e.g., subtitles, recording equipment) and wide-angle lens distortions unrelated to photographic adjustments, we apply a two-step post-processing pipeline to each extracted pair. First an image editing model removes extraneous occlusions, and then a geometric calibration module corrects wide-angle distortion. Three aesthetics-trained experts then cross-review every candidate pair, retaining only samples with strict scene consistency and clearly visible visual improvements.

Ultimately, ShotPath-Bench comprises 1,000 before-after pairs across human, architecture, street, and nature categories, with 254, 254, 248, and 244 pairs, respectively.

\subsection{Evaluation protocol}
\label{sec:eval_protocol}

ShotPath-Bench uses the before--after image pair as the evaluation reference. Given the target image $I_b$ and query $q$, the evaluated model generates guidance $y$. The MLLM judge then receives $I_b$, the expert-improved version $I_a$, and $y$ to score the guidance against the objects, regions, and visible changes in the pair.

Following the criterion-wise evaluation of AesGuide~\cite{ref1}, the MLLM judge evaluates the generated guidance on three criteria. (1) \textbf{Direction.} Actions are rewarded when both the target object and the adjustment direction match the visible change, and penalized for a wrong target, a wrong region, an opposite direction, or a different outcome. (2) \textbf{Specificity.} Guidance is rewarded for naming both a concrete object or region and a concrete extent of change, and penalized when either is missing. (3) \textbf{Actionability.} Guidance is rewarded for naming one operation in shooting, editing, or framing, such as crop, focus, exposure, or camera position, and penalized when it asks for a change without naming the operation or only describes the image. Each criterion is scored on a three-point scale $[0, 1, 2]$.

\subsection{Evaluation analysis}
\label{sec:evaluation-analysis}
To validate whether before-after image pairs mitigate the limitations of text references, we hold the candidate guidance fixed and vary only the reference type. We sample 200 image pairs from ShotPath-Bench. For each pair, a strong MLLM~\cite{qwen35a17b} inspects both images and marks two visible adjustments, designating one as the tested adjustment, from which a small LLM writes a matching guidance aligned with its direction and an opposite guidance reversing it. We then construct a full reference stating both adjustments and a missing reference omitting the tested adjustment, as well as a detailed reference specifying the direction of the tested adjustment and a vague reference naming the adjustment without its direction. A text-reference judge and an image-pair judge evaluate the same guidance.

We adopt Qwen3.5-397B-A17B and GPT-5.5~\cite{gpt55} as the judges. The text-reference judge uses the AesGuide Completeness and Preciseness criteria~\cite{ref1}, accepting a guidance when both scores are at least 1. The image-pair judge uses Direction and accepts a guidance when the score is at least 1. Because it does not receive the text reference, each guidance is scored once and reused in both comparisons. \cref{tab:controlled_evaluation} reports the full results.

\textbf{Robustness to omitted adjustments.} When the reference omits the tested adjustment, both judge models accept almost no matching guidance, whereas the image-pair judge still accepts them (above $93\%$), because the after image records the change.

\textbf{Sensitivity to vague directions.} When the reference omits the direction, both judge models accept almost all opposite guidances, whereas the image-pair judge rejects most of them while continuing to accept matching guidances, because the after image records the direction.

Both judge models exhibit a similar trend. As Qwen3.5-397B-A17B accepts fewer opposite guidances, we adopt it as the default judge in subsequent experiments.

\begin{table}[t]
\centering
\caption{Controlled evaluation on 200 image pairs. Match and Opp. denote the acceptance rates of matching and opposite guidances.}
\label{tab:controlled_evaluation}
\footnotesize
\setlength{\tabcolsep}{3pt}
\renewcommand{\arraystretch}{1.08}
\begin{tabularx}{\linewidth}{@{}p{66pt}>{\hsize=1.35\hsize\linewidth=\hsize\centering\arraybackslash}X>{\hsize=0.65\hsize\linewidth=\hsize\centering\arraybackslash}X@{}}
\toprule[.6pt]
\multicolumn{3}{@{}l}{\textbf{Omitted adjustments}} \\
\midrule[.35pt]
\textbf{Input} & \textbf{Qwen3.5-397B-A17B} & \textbf{GPT-5.5} \\
\cmidrule(lr){2-2}\cmidrule(l){3-3}
 & Match~$\uparrow$ & Match~$\uparrow$ \\
\midrule[.35pt]
Full reference & 99.5 & 100.0 \\
\rowcolor[rgb]{1.00,0.95,0.95}Missing reference & 2.0 & 6.5 \\
\addlinespace[2pt]
Image pair & 93.5 & 96.0 \\
\bottomrule[.6pt]
\end{tabularx}
\par\vspace{4pt}
\begin{tabularx}{\linewidth}{p{.34\linewidth}*{4}{>{\centering\arraybackslash}X}}
\toprule[.6pt]
\multicolumn{5}{@{}l}{\textbf{Vague directions}} \\
\midrule[.35pt]
\textbf{Input} & \multicolumn{2}{c}{\textbf{Qwen3.5-397B-A17B}} & \multicolumn{2}{c}{\textbf{GPT-5.5}} \\
\cmidrule(lr){2-3}\cmidrule(l){4-5}
 & Match~$\uparrow$ & Opp.~$\downarrow$ & Match~$\uparrow$ & Opp.~$\downarrow$ \\
\midrule[.35pt]
Detailed reference & 92.5 & 0.5 & 89.5 & 9.5 \\
\rowcolor[rgb]{1.00,0.95,0.95}Vague reference & 94.5 & 90.5 & 98.5 & 95.5 \\
\addlinespace[2pt]
Image pair & 93.5 & 6.0 & 96.0 & 27.5 \\
\bottomrule[.6pt]
\end{tabularx}
\end{table}

\section{ShotPilot}

\begin{figure*}[t]
\centering
\includegraphics[width=\textwidth]{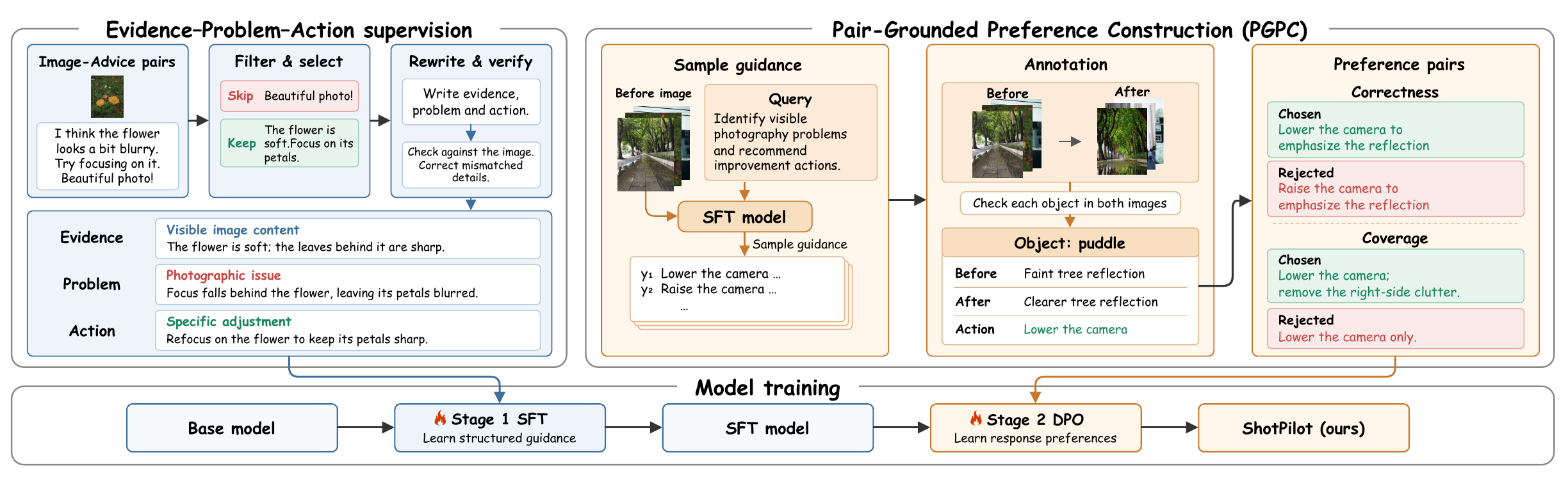}
\caption{Overview of ShotPilot data construction and two-stage training. Stage 1 rewrites image critiques into Evidence-Problem-Action guidance. Stage 2 constructs correctness and coverage preferences from before-after image pairs.}
\label{fig:2}
\end{figure*}

ShotPilot trains in two stages, as shown in \cref{fig:2}. Stage 1 uses supervised fine-tuning (SFT) so that the model learns to identify photographic problems and to state improvement actions in the EPA structure. Stage 2 uses direct preference optimization (DPO)~\cite{ref8} on preferences that PGPC constructs from before-after image pairs, improving the correctness and coverage of the guidance. The next two subsections describe the data for these two stages, and the last subsection presents the training objectives.

\subsection{Evidence-Problem-Action supervision}

Existing models exhibit two limitations in open-ended photographic guidance. Aesthetic-oriented MLLMs generate free-form text that mixes problems with actions and fails to specify target objects, making the guidance difficult to execute and verify action by action, as shown in Fig.~\ref{fig:5}. General MLLMs lack specialized photographic knowledge and struggle to identify the key aesthetic problems. To address both, we structure each photographic aspect into three components, namely \textbf{Evidence}, \textbf{Problem}, and \textbf{Action} (EPA). \textbf{Evidence} describes the relevant visual content, \textbf{Problem} diagnoses the specific aesthetic defect in that content, and \textbf{Action} prescribes a concrete adjustment to address it. Guidance may cover multiple aspects, with each action explicitly grounded in its supporting visual evidence and corresponding problem. This structured formulation teaches foundational photographic knowledge and enables Stage 2 to verify each action one by one against the before-after image pair.

We construct this supervision from photographic comments in DPC-Captions~\cite{ref13} and RPCD~\cite{ref14}. Many comments express only general praise (e.g., ``Beautiful photo!''), stating neither a problem nor an action, and therefore cannot serve as training targets. Rules and a small LLM retain only comments that identify a photographic problem and suggest an improvement. We define five aspects from photographic textbooks~\cite{freeman2007eye,freeman2010mind,clements1974composition} and the dominant problems in the comments, namely framing, camera position, subject, focus, and exposure. We retain comments belonging to these aspects, after which a strong MLLM verifies each retained comment against its image and rewrites consistent ones into EPA guidance. This process yields structured EPA examples, each grounding a photographic problem in its visual evidence and a concrete action. 

\subsection{Pair-Grounded Preference Construction}

Supervised fine-tuning only trains the model to imitate the wording of training guidance, leaving it unable to distinguish which guidance better matches the actual improvement. Existing methods either rely on computable rules, such as crop overlap, or depend on scorers that observe only the input image; the former cannot handle open-ended guidance, while the latter lacks the improved photograph to verify whether the suggested adjustment direction is correct. The after image provides precisely this missing record, allowing PGPC to construct preferences by verifying candidate guidance against the before-after image pair.

We sample candidate guidance from the Stage 1 model given the before images across four photographic scenes. A direct approach would pass both images and both pieces of candidate guidance to a single MLLM to determine which guidance is superior. However, in preliminary experiments, an MLLM receiving two images and multiple long texts simultaneously often confuses them, for example by treating the before image as the after image or misattributing one guidance to the other. PGPC therefore decouples visual verification from guidance comparison. A small LLM extracts the objects and regions mentioned in the sampled guidance. A strong MLLM then receives the before and after images and, for each object, records the problem in the before image and the direction of change in the after image. The same small LLM then compares the candidate guidance against these annotations. Because the annotated objects originate from the guidance and each is paired with a signed change direction, neither omission nor vague direction remains.

We then construct two types of preferences from the samples. A correctness preference favors the guidance whose object descriptions and adjustment directions both agree with the annotation. A coverage preference, when the two pieces of guidance are comparably correct, favors the guidance that covers more of the key changes. To mitigate position bias, each pair is compared in both presentation orders, and the preference is retained only when both orders select the same guidance.

Sampled guidance rarely achieves both high correctness and high coverage, limiting the quality of positive targets. We therefore also edit sampled guidance according to the annotations, passing the annotations from the comparison step together with a sampled guidance to the same model. Correcting an error rectifies an erroneous object or direction, removes contradictory actions, or adds a missing key action, producing the positive guidance. Introducing an error converts valid guidance into the paired negative guidance. After manual inspection of a sample of these pairs, the process yields the final preference pairs. None of these training pairs overlap with ShotPath-Bench.

\subsection{Training strategy}

In Stage 1, the input $x=(I,q)$ consists of the target image and the query. Given the target guidance $y$, SFT minimizes the cross-entropy between the predicted logits and the target tokens,
{\small
\begin{equation}
\mathcal{L}_{\mathrm{SFT}}=-\mathbb{E}_{(x,y)\sim\mathcal{D}_{\mathrm{SFT}}}
\Bigl[\sum_{t=1}^{|y|}\log\pi_\theta(y_t\mid x,y_{<t})\Bigr]
\end{equation}
}
where $\mathcal{D}_{\mathrm{SFT}}$ denotes the SFT training set of image-query inputs and EPA guidance. The resulting Stage 1 model samples the candidate guidance for PGPC and initializes Stage 2.

Stage 2 applies the standard DPO loss to the preference set $\mathcal{D}_{\mathrm{DPO}}=\{(x,y^+,y^-)\}$, where each input $x=(I_b,q)$ contains only the before image and the prompt, while $y^+$ and $y^-$ denote the chosen and rejected guidance, respectively. The Stage 1 model initializes the trainable policy $\pi_\theta$ and also serves as the frozen reference policy $\pi_{\mathrm{ref}}$. We minimize
{\small
\begin{equation}
\mathcal{L}_{\mathrm{DPO}}=-\log\sigma\Bigl(
\beta\log\frac{\pi_\theta(y^+\mid x)}{\pi_\theta(y^-\mid x)}
-\beta\log\frac{\pi_{\mathrm{ref}}(y^+\mid x)}{\pi_{\mathrm{ref}}(y^-\mid x)}
\Bigr)
\end{equation}
}
where $\sigma$ is the logistic function and $\beta$ controls deviation from the reference policy.

\section{Experiments}

\subsection{Implementation details}

\noindent\textbf{Models.} We evaluate four families of open-source MLLMs, namely Qwen3-VL~\cite{ref30}, LLaVA-OneVision~\cite{ref33}, MiniCPM-V~\cite{ref32}, and InternVL~\cite{ref31}. The resulting models are denoted as ShotPilot-Q, ShotPilot-L, ShotPilot-M, and ShotPilot-I, respectively. The comparison covers both 8B and 4B models, the corresponding base models, VENUS~\cite{ref1}, and ArtiMuse~\cite{ref36}.

\noindent\textbf{Training settings.} We construct the training data with a small LLM, Qwen3.5-35B-A3B, and a strong MLLM, Qwen3.5-397B-A17B~\cite{qwen35a17b}. Comment filtering and rewriting produce 5,199 EPA examples. Preference construction uses before images from 1,375 pairs and samples eight pieces of guidance per image, producing 2,012 preference pairs, of which 1,202 are correctness preferences and 810 are coverage preferences. Across all models and both stages, we resize images so that the longer side is at most 640 pixels while preserving the aspect ratio, and fine-tune the vision encoder, MLP projector, and language model with rank-32 LoRA~\cite{ref27} for three epochs at a batch size of 16. Stage 1 trains on these EPA examples with a learning rate of $1\times 10^{-4}$. Stage 2 trains on these preference pairs, sampled once from the Qwen3-VL-8B Stage 1 model and shared across backbones, using AdamW with a learning rate of $5\times 10^{-6}$ and $\beta=0.1$. The supplementary material provides the full implementation details.

\noindent\textbf{Evaluation settings.} We evaluate on ShotPath-Bench with Direction, Specificity, Actionability, and Mean, and on AesGuide~\cite{ref1} under its official setting. AesGuide scores Completeness, Preciseness, and Relevance against a text reference, together with their Mean. Qwen3.5-397B-A17B judges the guidance on both benchmarks and uses the same image-pair setting on ShotPath-Bench. Independent evaluations using GPT-5.5 as a secondary judge are provided in \cref{app:results}. All models share our generation setting, except VENUS, which uses its official setting because that setting scores higher on ShotPath-Bench.

\subsection{Main results}

\noindent\textbf{Quantitative analysis.} As shown in \cref{tab:1}, ShotPilot improves every backbone at both scales and surpasses VENUS and ArtiMuse on every criterion. Direction rises by 0.61 to 1.03 on the 8B models and by 0.59 to 1.09 on the 4B models, and Specificity rises by up to 0.70. On Qwen3-VL-8B, Direction rises from 0.66 to 1.38 and Mean from 1.43 to 1.76. These gains are largest on Direction and Specificity, the criteria that record whether an adjustment matches the image pair and whether it names the object and the action.

\begin{table*}[!t]
\centering
\caption{Evaluation results on ShotPath-Bench. Mean averages the three criteria. Expert denotes human evaluation. Gains are relative to each preceding base model. Bold and underline mark the best and second-best scores within each model-scale group.}
\label{tab:1}
\begin{adjustbox}{width=0.95\textwidth,center}
\small
\renewcommand{\arraystretch}{1.08}
\setlength{\tabcolsep}{4pt}
\begin{tabularx}{\textwidth}{@{}>{\hsize=1.8\hsize\linewidth=\hsize\raggedright\arraybackslash}X|>{\hsize=0.84\hsize\linewidth=\hsize\centering\arraybackslash}X>{\hsize=0.84\hsize\linewidth=\hsize\centering\arraybackslash}X>{\hsize=0.84\hsize\linewidth=\hsize\centering\arraybackslash}X>{\hsize=0.84\hsize\linewidth=\hsize\centering\arraybackslash}X|>{\hsize=0.84\hsize\linewidth=\hsize\centering\arraybackslash}X@{}}
\toprule
\multicolumn{1}{c|}{\textbf{Model}} & \textbf{Direction} & \textbf{Specificity} & \textbf{Actionability} & \textbf{Mean}  & \textbf{Expert} \\
\midrule
\rowcolor{black!4}\multicolumn{6}{c}{\textbf{Aesthetic models}} \\
\specialrule{0.35pt}{1pt}{1pt}
VENUS (Qwen-VL-Chat)~\cite{ref1} & 0.88 & 1.31 & 1.40 & 1.20  & 0.54 \\
ArtiMuse (InternVL3-8B)~\cite{ref36} & 0.85 & 1.33 & 1.68 & 1.29  & 0.79 \\
\midrule
\rowcolor{black!4}\multicolumn{6}{c}{\textbf{8B models}} \\
\specialrule{0.35pt}{1pt}{1pt}
Qwen3-VL~\cite{ref30} & 0.66 & 1.63 & 2.00 & 1.43  & 1.34 \\
\textbf{ShotPilot-Q (ours)} & \textbf{1.38}\,{\scriptsize \textcolor{gain}{+0.72}} & 1.91\,{\scriptsize \textcolor{gain}{+0.28}} & 2.00 & \textbf{1.76}\,{\scriptsize \textcolor{gain}{+0.33}}  & \textbf{1.56}\,{\scriptsize \textcolor{gain}{+0.22}} \\
\specialrule{0.35pt}{1pt}{1pt}
LLaVA-OneVision-2~\cite{ref33} & 0.33 & 1.22 & 1.96 & 1.17  & 1.26 \\
\textbf{ShotPilot-L (ours)} & \underline{1.36}\,{\scriptsize \textcolor{gain}{+1.03}} & \underline{1.92}\,{\scriptsize \textcolor{gain}{+0.70}} & 2.00 & \textbf{1.76}\,{\scriptsize \textcolor{gain}{+0.59}}  & 1.52\,{\scriptsize \textcolor{gain}{+0.26}} \\
\specialrule{0.35pt}{1pt}{1pt}
MiniCPM-V-4.5~\cite{ref32} & 0.74 & 1.63 & 2.00 & 1.46  & 1.35 \\
\textbf{ShotPilot-M (ours)} & 1.35\,{\scriptsize \textcolor{gain}{+0.61}} & \textbf{1.93}\,{\scriptsize \textcolor{gain}{+0.30}} & 2.00 & \textbf{1.76}\,{\scriptsize \textcolor{gain}{+0.30}}  & 1.51\,{\scriptsize \textcolor{gain}{+0.16}} \\
\specialrule{0.35pt}{1pt}{1pt}
InternVL3.5~\cite{ref31} & 0.52 & 1.32 & 1.99 & 1.28  & 1.26 \\
\textbf{ShotPilot-I (ours)} & 1.33\,{\scriptsize \textcolor{gain}{+0.81}} & 1.86\,{\scriptsize \textcolor{gain}{+0.54}} & 2.00 & \underline{1.73}\,{\scriptsize \textcolor{gain}{+0.45}}  & \underline{1.54}\,{\scriptsize \textcolor{gain}{+0.28}} \\
\midrule
\rowcolor{black!4}\multicolumn{6}{c}{\textbf{4B models}} \\
\specialrule{0.35pt}{1pt}{1pt}
Qwen3-VL~\cite{ref30} & 0.67 & 1.50 & 1.99 & 1.39  & 1.31 \\
\textbf{ShotPilot-Q (ours)} & \underline{1.26}\,{\scriptsize\textcolor{gain}{+0.59}} & \textbf{1.84}\,{\scriptsize\textcolor{gain}{+0.34}} & 2.00 & \underline{1.70}\,{\scriptsize\textcolor{gain}{+0.31}}  & 1.50\,{\scriptsize\textcolor{gain}{+0.19}} \\
\specialrule{0.35pt}{1pt}{1pt}
LLaVA-OneVision-1.5~\cite{llavaov15} & 0.19 & 1.12 & 1.95 & 1.09  & 1.29 \\
\textbf{ShotPilot-L (ours)} & 1.22\,{\scriptsize \textcolor{gain}{+1.03}} & 1.78\,{\scriptsize \textcolor{gain}{+0.66}} & 1.99 & 1.66\,{\scriptsize \textcolor{gain}{+0.57}}  & 1.45\,{\scriptsize \textcolor{gain}{+0.16}} \\
\specialrule{0.35pt}{1pt}{1pt}
MiniCPM-V-4.0~\cite{minicpmv4} & 0.32 & 1.19 & 1.96 & 1.16  & 1.25 \\
\textbf{ShotPilot-M (ours)} & 1.13\,{\scriptsize\textcolor{gain}{+0.81}} & 1.79\,{\scriptsize\textcolor{gain}{+0.60}} & 2.00 & 1.64\,{\scriptsize\textcolor{gain}{+0.48}}  & \underline{1.51}\,{\scriptsize\textcolor{gain}{+0.26}} \\
\specialrule{0.35pt}{1pt}{1pt}
InternVL3.5~\cite{ref31} & 0.23 & 1.15 & 1.96 & 1.11  & 1.29 \\
\textbf{ShotPilot-I (ours)} & \textbf{1.32}\,{\scriptsize\textcolor{gain}{+1.09}} & \underline{1.83}\,{\scriptsize\textcolor{gain}{+0.68}} & 2.00 & \textbf{1.72}\,{\scriptsize\textcolor{gain}{+0.61}}  & \textbf{1.54}\,{\scriptsize\textcolor{gain}{+0.25}} \\
\bottomrule
\end{tabularx}
\end{adjustbox}
\end{table*}

\noindent\textbf{Agreement with experts.} Twelve aesthetics-trained experts blind-review a selected subset of 100 image pairs, using the same prompt and rubric as the automated judge. As shown in the Expert column of \cref{tab:1}, every ShotPilot model ranks above its base model. The rubrics are in the supplementary material. PGPC uses the automated judge as its pair annotator, and 8B ShotPilot-Q surpasses that judge in Mean (1.76 vs.\ 1.73) and Direction (1.38 vs.\ 1.28, \cref{tab:supp:frontier_mllms}). ShotPilot therefore learns guidance that transfers beyond the teacher.

\noindent\textbf{Transfer across backbones and scenes.} The same EPA supervision and preference pool produce these consistent gains across four distinct model families and both model scales, demonstrating strong cross-architecture generalization without requiring backbone-specific data regeneration. Specifically, we construct this preference pool once from the Qwen3-VL-8B Stage 1 model and directly reuse it to train all other backbones, confirming that the learned preference signals are model-agnostic and transferable.

Furthermore, the framework generalizes robustly across diverse photographic domains. As shown in \cref{tab:scene_direction}, on Qwen3-VL-8B both training stages substantially raise Direction across all four evaluated categories on ShotPath-Bench, including human, architecture, street, and nature. These results verify that the approach remains reliable across these scenes.

{
\setlength{\intextsep}{4pt}
\begin{table}[H]
\centering
\caption{Direction by scene on ShotPath-Bench.}
\label{tab:scene_direction}
\footnotesize
\renewcommand{\arraystretch}{1.05}
\setlength{\tabcolsep}{1pt}
\begin{tabular*}{\columnwidth}{@{\extracolsep{\fill}}l|cccc@{}}
\toprule
\multicolumn{1}{c|}{\textbf{Model}} & \textbf{Human} & \textbf{Architecture} & \textbf{Street} & \textbf{Nature} \\
\midrule
Base & 0.39 & 0.63 & 0.78 & 0.85 \\
Stage 1 & 0.97 & 1.13 & 1.19 & 0.96 \\
\textbf{ShotPilot (ours)} & \textbf{1.19} & \textbf{1.41} & \textbf{1.56} & \textbf{1.35} \\
\bottomrule
\end{tabular*}
\end{table}
}

\begin{figure*}[t]
\centering
\includegraphics[width=0.88\textwidth]{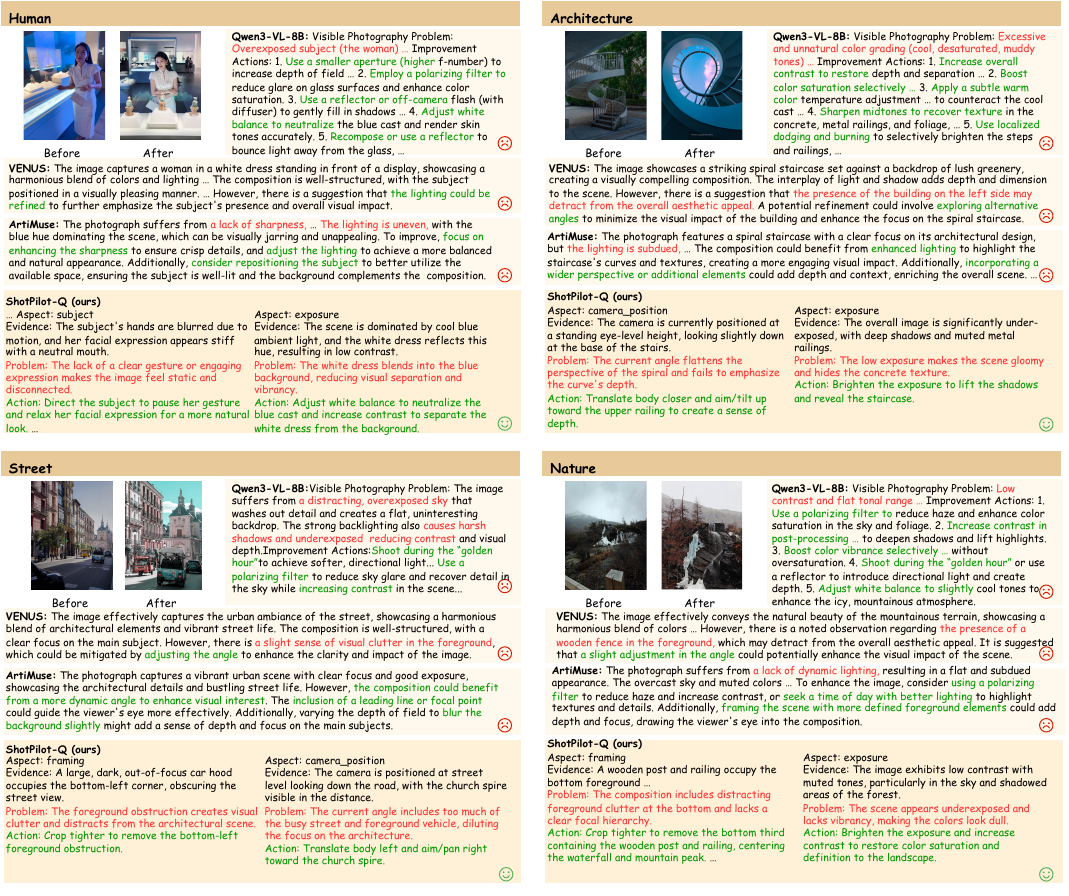}
\caption{Qualitative comparison of ShotPilot, Qwen3-VL-8B, VENUS, and ArtiMuse across the four ShotPath-Bench scenes. Red highlights current problems, and green highlights adjustment guidance. ShotPilot specifies the affected objects and adjustment directions recorded by the before-after image pairs.}
\label{fig:multiscene}
\end{figure*}

\noindent\textbf{Evaluation on AesGuide.} As shown in \cref{tab:2}, the same training data raises Completeness and Preciseness over each base model under the official AesGuide setting, and each ShotPilot Mean exceeds VENUS and ArtiMuse. These gains show that EPA supervision and pair-grounded preferences remain effective when the reference is expert text.

\begin{table}[t]
\centering
\caption{Evaluation results on AesGuide. Mean averages the three criteria. Gains are relative to each preceding base model. Bold and underline mark the best and second-best scores.}
\label{tab:2}
\fontsize{7.5}{9}\selectfont
\renewcommand{\arraystretch}{1.08}
\setlength{\tabcolsep}{1pt}
\begin{tabularx}{\columnwidth}{@{}>{\raggedright\arraybackslash}p{80pt}|>{\hsize=1.23\hsize\linewidth=\hsize\centering\arraybackslash}X>{\hsize=1.01\hsize\linewidth=\hsize\centering\arraybackslash}X>{\hsize=0.91\hsize\linewidth=\hsize\centering\arraybackslash}X>{\hsize=0.85\hsize\linewidth=\hsize\centering\arraybackslash}X@{}}
\toprule
\multicolumn{1}{c|}{\textbf{Model}} & \textbf{Completeness} & \textbf{Preciseness} & \textbf{Relevance} & \textbf{Mean} \\
\midrule
\rowcolor{black!4}\multicolumn{5}{c}{\textbf{Aesthetic models}} \\
\specialrule{0.35pt}{1pt}{1pt}
\mbox{VENUS~\cite{ref1}} & 0.76 & 1.06 & \underline{1.96} & 1.26 \\
\mbox{ArtiMuse~\cite{ref36}} & 0.80 & 1.04 & 1.65 & 1.16 \\
\midrule
\rowcolor{black!4}\multicolumn{5}{c}{\textbf{8B models}} \\
\specialrule{0.35pt}{1pt}{1pt}
\mbox{Qwen3-VL~\cite{ref30}} & 0.93 & 1.02 & 1.14 & 1.03 \\
\mbox{\textbf{ShotPilot-Q (ours)}} & 1.11\,{\fontsize{6}{7}\selectfont\textcolor{gain}{+0.18}} & \textbf{1.11}\,{\fontsize{6}{7}\selectfont\textcolor{gain}{+0.09}} & \textbf{2.00} & \textbf{1.41}\,{\fontsize{6}{7}\selectfont\textcolor{gain}{+0.38}} \\
\specialrule{0.35pt}{1pt}{1pt}
\mbox{LLaVA-OneVision-2~\cite{ref33}} & 0.06 & 0.22 & 0.00 & 0.10 \\
\mbox{\textbf{ShotPilot-L (ours)}} & 1.05\,{\fontsize{6}{7}\selectfont\textcolor{gain}{+0.99}} & 1.08\,{\fontsize{6}{7}\selectfont\textcolor{gain}{+0.86}} & \textbf{2.00} & 1.38\,{\fontsize{6}{7}\selectfont\textcolor{gain}{+1.28}} \\
\specialrule{0.35pt}{1pt}{1pt}
\mbox{MiniCPM-V-4.5~\cite{ref32}} & 0.57 & 0.80 & 0.68 & 0.68 \\
\mbox{\textbf{ShotPilot-M (ours)}} & \textbf{1.15}\,{\fontsize{6}{7}\selectfont\textcolor{gain}{+0.58}} & \underline{1.09}\,{\fontsize{6}{7}\selectfont\textcolor{gain}{+0.29}} & \textbf{2.00} & \textbf{1.41}\,{\fontsize{6}{7}\selectfont\textcolor{gain}{+0.73}} \\
\specialrule{0.35pt}{1pt}{1pt}
\mbox{InternVL3.5~\cite{ref31}} & 0.13 & 0.40 & 0.03 & 0.19 \\
\mbox{\textbf{ShotPilot-I (ours)}} & \underline{1.13}\,{\fontsize{6}{7}\selectfont\textcolor{gain}{+1.00}} & 1.04\,{\fontsize{6}{7}\selectfont\textcolor{gain}{+0.64}} & \textbf{2.00} & \underline{1.39}\,{\fontsize{6}{7}\selectfont\textcolor{gain}{+1.20}} \\
\bottomrule
\end{tabularx}
\end{table}

\noindent\textbf{Qualitative analyses.}  As shown in \cref{fig:multiscene}, the gap is consistent across human, architecture, street, and nature. Qwen, VENUS, and ArtiMuse often name a generic adjustment, such as exposure, color, or framing, and leave the object or the direction unspecified, as well as not identifying the problem of the image. The adjustments recommended by ShotPilot are consistent with the changes recorded in the expert-improved image, whether the issue concerns color, camera position, or foreground clutter. The comparison shows that the gain is not tied to one scene. Across these four cases, ShotPilot states what to change and which way to change it.

\subsection{Ablation studies}

\noindent\textbf{Effect of the two training stages.} All ablation studies below are conducted on Qwen3-VL-8B. The two stages are complementary, and the full procedure achieves the best performance. As shown in \cref{tab:3}, removing either stage lowers Direction, Specificity, and Mean. Stage 1 installs the EPA structure, and Stage 2 aligns the guidance with the before-after image pair. Each Stage 2 setting uses preferences constructed from its corresponding starting model. Both stages are required.

\begin{table}[t]
\centering
\caption{Ablation of the two training stages on ShotPath-Bench. Each Stage 2 setting uses preferences constructed from guidance sampled by its starting model.}
\label{tab:3}
\small
\renewcommand{\arraystretch}{1.05}
\setlength{\tabcolsep}{1.6pt}
\begin{tabularx}{\columnwidth}{@{}>{\hsize=1.65\hsize\linewidth=\hsize\raggedright\arraybackslash}X|>{\hsize=0.85\hsize\linewidth=\hsize\centering\arraybackslash}X>{\hsize=0.90\hsize\linewidth=\hsize\centering\arraybackslash}X>{\hsize=1.05\hsize\linewidth=\hsize\centering\arraybackslash}X>{\hsize=0.55\hsize\linewidth=\hsize\centering\arraybackslash}X@{}}
\toprule
\textbf{Setting} & \textbf{Direction} & \textbf{Specificity} & \textbf{Actionability} & \textbf{Mean} \\
\midrule
Base & 0.66 & 1.63 & 2.00 & 1.43 \\
w/o Stage 2 & 1.06 & 1.84 & 2.00 & 1.63 \\
w/o Stage 1 & 1.22 & 1.86 & 2.00 & 1.69 \\
\rowcolor{black!7}\textbf{ShotPilot (ours)} & \textbf{1.38} & \textbf{1.91} & 2.00 & \textbf{1.76} \\
\bottomrule
\end{tabularx}
\end{table}

\noindent\textbf{Effect of correctness and coverage preferences.} Both preference types are beneficial, and combining them yields the best results. As shown in \cref{tab:preference_components}, the combination achieves the highest Direction, Specificity, and Mean. Correctness maintains directional consistency with the image pair, while coverage preserves the key changes recorded by the pair. Either type alone is insufficient.

\begin{table}[t]
\centering
\caption{Ablation of correctness and coverage preferences on ShotPath-Bench. All variants are initialized from the same Stage 1 model.}
\label{tab:preference_components}
\small
\renewcommand{\arraystretch}{1.05}
\setlength{\tabcolsep}{1.6pt}
\begin{tabularx}{\columnwidth}{@{}>{\hsize=1.65\hsize\linewidth=\hsize\raggedright\arraybackslash}X|>{\hsize=0.85\hsize\linewidth=\hsize\centering\arraybackslash}X>{\hsize=0.90\hsize\linewidth=\hsize\centering\arraybackslash}X>{\hsize=1.05\hsize\linewidth=\hsize\centering\arraybackslash}X>{\hsize=0.55\hsize\linewidth=\hsize\centering\arraybackslash}X@{}}
\toprule
\textbf{Setting} & \textbf{Direction} & \textbf{Specificity} & \textbf{Actionability} & \textbf{Mean} \\
\midrule
w/o coverage & 1.27 & 1.88 & 2.00 & 1.72 \\
w/o correctness & 1.21 & 1.88 & 2.00 & 1.70 \\
\rowcolor{black!7}\textbf{ShotPilot (ours)} & \textbf{1.38} & \textbf{1.91} & 2.00 & \textbf{1.76} \\
\bottomrule
\end{tabularx}
\end{table}

\Needspace{6\baselineskip}
\section{Conclusion}

In this work, we introduce ShotPath-Bench to evaluate open-ended photographic guidance using before-after image pairs. When a text reference omits an adjustment or leaves its direction unspecified, image-pair evaluation still accepts matching guidance and rejects most opposite directions. We further propose ShotPilot, which grounds actions in visual evidence and specific problems during Stage 1 via Evidence-Problem-Action supervision, and improves guidance correctness and coverage using preferences from PGPC in Stage 2. Extensive experiments demonstrate that both training stages contribute complementary gains, yielding consistent improvements across all four scenes and outperforming comparably sized baselines.

\clearpage
{
    \small
    \bibliographystyle{ieeenat_fullname}
    \bibliography{main,appendix_refs}

\begin{thebibliography}{40}
\providecommand{\natexlab}[1]{#1}
\providecommand{\url}[1]{\texttt{#1}}
\expandafter\ifx\csname urlstyle\endcsname\relax
  \providecommand{\doi}[1]{doi: #1}\else
  \providecommand{\doi}{doi: \begingroup \urlstyle{rm}\Url}\fi

\bibitem[An et~al.(2025)An, Xie, Yang, et~al.]{llavaov15}
Xiang An, Yin Xie, Kaicheng Yang, et~al.
\newblock {LLaVA-OneVision-1.5: Fully Open Framework for Democratized
  Multimodal Training}.
\newblock arXiv:2509.23661, 2025.

\bibitem[An et~al.(2026)An, Xie, Tang, et~al.]{ref33}
Xiang An, Yin Xie, Feilong Tang, et~al.
\newblock {LLaVA-OneVision-2: Towards Next-Generation Perceptual Intelligence}.
\newblock arXiv:2605.25979, 2026.

\bibitem[Bai et~al.(2025)Bai, Cai, Chen, et~al.]{ref30}
Shuai Bai, Yuxuan Cai, Ruizhe Chen, et~al.
\newblock {Qwen3-VL Technical Report}.
\newblock arXiv:2511.21631, 2025.

\bibitem[Cao et~al.(2026)Cao, Ma, Li, et~al.]{ref36}
Shuo Cao, Nan Ma, Jiayang Li, et~al.
\newblock {ArtiMuse: Fine-Grained Image Aesthetics Assessment with Joint
  Scoring and Expert-Level Understanding}.
\newblock In \emph{CVPR}, pages 15313--15322, 2026.

\bibitem[Chang et~al.(2017)Chang, Lu, and Chen]{ref12}
Kuang-Yu Chang, Kung-Hung Lu, and Chu-Song Chen.
\newblock {Aesthetic Critiques Generation for Photos}.
\newblock In \emph{ICCV}, pages 3514--3523, 2017.

\bibitem[Chen et~al.(2017)Chen, Huang, Chang, et~al.]{ref40}
Yi-Ling Chen, Tzu-Wei Huang, Kai-Han Chang, et~al.
\newblock {Quantitative Analysis of Automatic Image Cropping Algorithms: A
  Dataset and Comparative Study}.
\newblock In \emph{WACV}, pages 226--234, 2017.

\bibitem[Clements and Rosenfeld(1974)]{clements1974composition}
Ben Clements and David Rosenfeld.
\newblock \emph{{Photographic Composition}}.
\newblock Prentice-Hall, 1974.

\bibitem[Du et~al.(2026{\natexlab{a}})Du, He, and Peng]{ref1}
Tianxiang Du, Hulingxiao He, and Yuxin Peng.
\newblock {Venus: Benchmarking and Empowering Multimodal Large Language Models
  for Aesthetic Guidance and Cropping}.
\newblock arXiv:2602.23980, 2026{\natexlab{a}}.

\bibitem[Du et~al.(2026{\natexlab{b}})Du, He, and Peng]{ref43}
Tianxiang Du, Hulingxiao He, and Yuxin Peng.
\newblock {AesFormer: Transform Everyday Photos into Beautiful Memories}.
\newblock In \emph{ICML}, 2026{\natexlab{b}}.

\bibitem[Fang et~al.(2014)Fang, Lin, Mech, et~al.]{ref41}
Chen Fang, Zhe Lin, Radomir Mech, et~al.
\newblock {Automatic Image Cropping using Visual Composition, Boundary
  Simplicity and Content Preservation Models}.
\newblock In \emph{ACM MM}, pages 1105--1108, 2014.

\bibitem[Freeman(2007)]{freeman2007eye}
Michael Freeman.
\newblock \emph{{The Photographer's Eye: Composition and Design for Better
  Digital Photos}}.
\newblock Ilex, 2007.

\bibitem[Freeman(2010)]{freeman2010mind}
Michael Freeman.
\newblock \emph{{The Photographer's Mind: Creative Thinking for Better Digital
  Photos}}.
\newblock Ilex, 2010.

\bibitem[Hong et~al.(2021)Hong, Du, Xian, et~al.]{ref37}
Chaoyi Hong, Shuaiyuan Du, Ke Xian, et~al.
\newblock {Composing Photos Like a Photographer}.
\newblock In \emph{CVPR}, pages 7057--7066, 2021.

\bibitem[Hu et~al.(2022)Hu, Shen, Wallis, et~al.]{ref27}
Edward~J. Hu, Yelong Shen, Phillip Wallis, et~al.
\newblock {LoRA: Low-Rank Adaptation of Large Language Models}.
\newblock In \emph{ICLR}, 2022.

\bibitem[Huang et~al.(2024{\natexlab{a}})Huang, Sheng, Yang, et~al.]{ref5}
Yipo Huang, Xiangfei Sheng, Zhichao Yang, et~al.
\newblock {AesExpert: Towards Multi-modality Foundation Model for Image
  Aesthetics Perception}.
\newblock In \emph{ACM MM}, pages 5911--5920, 2024{\natexlab{a}}.

\bibitem[Huang et~al.(2024{\natexlab{b}})Huang, Yuan, Sheng, et~al.]{ref19}
Yipo Huang, Quan Yuan, Xiangfei Sheng, et~al.
\newblock {AesBench: An Expert Benchmark for Multimodal Large Language Models
  on Image Aesthetics Perception}.
\newblock arXiv:2401.08276, 2024{\natexlab{b}}.

\bibitem[Jia et~al.(2022)Jia, Huang, Fu, et~al.]{jia2022rethinking}
Gengyun Jia, Huaibo Huang, Chaoyou Fu, et~al.
\newblock {Rethinking Image Cropping: Exploring Diverse Compositions From
  Global Views}.
\newblock In \emph{CVPR}, pages 2446--2455, 2022.

\bibitem[Jin et~al.(2019)Jin, Wu, Zhao, et~al.]{ref13}
Xin Jin, Le Wu, Geng Zhao, et~al.
\newblock {Aesthetic Attributes Assessment of Images}.
\newblock In \emph{ACM MM}, pages 311--319, 2019.

\bibitem[Ke et~al.(2023)Ke, Ye, Yu, et~al.]{ref15}
Junjie Ke, Keren Ye, Jiahui Yu, et~al.
\newblock {VILA: Learning Image Aesthetics from User Comments with
  Vision-Language Pretraining}.
\newblock In \emph{CVPR}, pages 10041--10051, 2023.

\bibitem[Kong et~al.(2016)Kong, Shen, Lin, et~al.]{ref42}
Shu Kong, Xiaohui Shen, Zhe Lin, et~al.
\newblock {Photo Aesthetics Ranking Network with Attributes and Content
  Adaptation}.
\newblock In \emph{ECCV}, pages 662--679, 2016.

\bibitem[Lee et~al.(2024)Lee, Kim, Park, et~al.]{ref25}
Seongyun Lee, Seungone Kim, Sue~Hyun Park, et~al.
\newblock {Prometheus-Vision: Vision-Language Model as a Judge for Fine-Grained
  Evaluation}.
\newblock In \emph{Findings of ACL}, pages 11286--11315, 2024.

\bibitem[Li et~al.(2018)Li, Wu, Zhang, et~al.]{ref38}
Debang Li, Huikai Wu, Junge Zhang, et~al.
\newblock {A2-RL: Aesthetics Aware Reinforcement Learning for Image Cropping}.
\newblock In \emph{CVPR}, pages 8193--8201, 2018.

\bibitem[Li et~al.(2026)Li, Fang, Hu, et~al.]{ref9}
Jiayu Li, Yixiao Fang, Tianyu Hu, et~al.
\newblock {ShutterMuse: Capture-Time Photography Guidance with MLLMs}.
\newblock arXiv:2606.25763, 2026.

\bibitem[Murray et~al.(2012)Murray, Marchesotti, and Perronnin]{ref10}
Naila Murray, Luca Marchesotti, and Florent Perronnin.
\newblock {AVA: A Large-Scale Database for Aesthetic Visual Analysis}.
\newblock In \emph{CVPR}, pages 2408--2415, 2012.

\bibitem[Nieto et~al.(2022)Nieto, Celona, and Labrador]{ref14}
Daniel~Vera Nieto, Luigi Celona, and Clara~Fernandez Labrador.
\newblock {Understanding Aesthetics with Language: A Photo Critique Dataset for
  Aesthetic Assessment}.
\newblock In \emph{NeurIPS Datasets and Benchmarks Track}, 2022.

\bibitem[{OpenAI}(2026)]{gpt55}
{OpenAI}.
\newblock {GPT-5.5 System Card}.
\newblock System card, 2026.

\bibitem[OpenBMB(2025)]{minicpmv4}
OpenBMB.
\newblock {MiniCPM-V 4.0}.
\newblock Model release, 2025.

\bibitem[Qi et~al.(2025)Qi, Zhao, Shi, et~al.]{ref20}
Daiqing Qi, Handong Zhao, Jing Shi, et~al.
\newblock {The Photographer's Eye: Teaching Multimodal Large Language Models to
  See, and Critique Like Photographers}.
\newblock In \emph{CVPR}, pages 24807--24816, 2025.

\bibitem[{Qwen Team}(2026)]{qwen35a17b}
{Qwen Team}.
\newblock {Qwen3.5-397B-A17B}.
\newblock Model release, 2026.

\bibitem[Rafailov et~al.(2023)Rafailov, Sharma, Mitchell, et~al.]{ref8}
Rafael Rafailov, Archit Sharma, Eric Mitchell, et~al.
\newblock {Direct Preference Optimization: Your Language Model is Secretly a
  Reward Model}.
\newblock In \emph{NeurIPS}, 2023.

\bibitem[Talebi and Milanfar(2018)]{ref11}
Hossein Talebi and Peyman Milanfar.
\newblock {NIMA: Neural Image Assessment}.
\newblock \emph{IEEE TIP}, 27\penalty0 (8):\penalty0 3998--4011, 2018.

\bibitem[Wang et~al.(2025)Wang, Gao, Gu, et~al.]{ref31}
Weiyun Wang, Zhangwei Gao, Lixin Gu, et~al.
\newblock {InternVL3.5: Advancing Open-Source Multimodal Models in Versatility,
  Reasoning, and Efficiency}.
\newblock arXiv:2508.18265, 2025.

\bibitem[Wei et~al.(2018)Wei, Zhang, Shen, et~al.]{ref22}
Zijun Wei, Jianming Zhang, Xiaohui Shen, et~al.
\newblock {Good View Hunting: Learning Photo Composition from Dense View
  Pairs}.
\newblock In \emph{CVPR}, pages 5437--5446, 2018.

\bibitem[Xiong et~al.(2025)Xiong, Wang, Guo, et~al.]{ref6}
Tianyi Xiong, Xiyao Wang, Dong Guo, et~al.
\newblock {LLaVA-Critic: Learning to Evaluate Multimodal Models}.
\newblock In \emph{CVPR}, pages 13618--13628, 2025.

\bibitem[Yao et~al.(2025)Yao, Zheng, Yuan, et~al.]{ref4}
Lujian Yao, Siming Zheng, Xinbin Yuan, et~al.
\newblock {Photography Perspective Composition: Towards Aesthetic Perspective
  Recommendation}.
\newblock In \emph{NeurIPS}, 2025.

\bibitem[You et~al.(2026)You, Wang, Zhang, et~al.]{ref2}
Zhiyuan You, Ke Wang, He Zhang, et~al.
\newblock {PhotoFramer: Multi-modal Image Composition Instruction}.
\newblock In \emph{CVPR}, pages 10197--10207, 2026.

\bibitem[Yu et~al.(2025)Yu, Wang, Wang, et~al.]{ref32}
Tianyu Yu, Zefan Wang, Chongyi Wang, et~al.
\newblock {MiniCPM-V 4.5: Cooking Efficient MLLMs via Architecture, Data, and
  Training Recipe}.
\newblock arXiv:2509.18154, 2025.

\bibitem[Zeng et~al.(2022)Zeng, Li, Cao, et~al.]{ref21}
Hui Zeng, Lida Li, Zisheng Cao, et~al.
\newblock {Grid Anchor based Image Cropping: A New Benchmark and An Efficient
  Model}.
\newblock \emph{IEEE TPAMI}, 44\penalty0 (3):\penalty0 1304--1319, 2022.

\bibitem[Zhang et~al.(2026)Zhang, Ding, Jiang, et~al.]{ref3}
Ke Zhang, Tianyu Ding, Jiachen Jiang, et~al.
\newblock {ProCrop: Learning Aesthetic Image Cropping from Professional
  Compositions}.
\newblock In \emph{AAAI}, pages 12600--12608, 2026.

\bibitem[Zhou et~al.(2024)Zhou, Wang, Lin, et~al.]{ref18}
Zhaokun Zhou, Qiulin Wang, Bin Lin, et~al.
\newblock {UNIAA: A Unified Multi-modal Image Aesthetic Assessment Baseline and
  Benchmark}.
\newblock arXiv:2404.09619, 2024.

\end{thebibliography}
}

\clearpage
\appendix
\makeatletter
\@addtoreset{table}{section}
\@addtoreset{figure}{section}
\makeatother
\renewcommand{\thetable}{\thesection\arabic{table}}
\renewcommand{\thefigure}{\thesection\arabic{figure}}
\captionsetup{hypcap=false}
\raggedbottom
\setcounter{topnumber}{4}
\setcounter{dbltopnumber}{4}
\setcounter{totalnumber}{8}
\renewcommand{\topfraction}{0.92}
\renewcommand{\dbltopfraction}{0.92}
\renewcommand{\textfraction}{0.06}
\renewcommand{\floatpagefraction}{0.80}
\renewcommand{\dblfloatpagefraction}{0.80}
\setlength{\floatsep}{10pt plus 2pt minus 2pt}
\setlength{\dblfloatsep}{10pt plus 2pt minus 2pt}
\twocolumn[{%
\begin{center}
    {\Large\bfseries ShotPath: Evaluating and Improving Photographic Guidance with Before-After Image Pairs\\[4pt]Supplementary Material}
\end{center}
\vspace{1em}
}]

\noindent This supplementary material follows the structure of the main paper. \cref{app:benchmark,app:evaluation} detail ShotPath-Bench construction and the evaluation protocol (Sections~3.1--3.3 of the main paper). \cref{app:construction,app:implementation} specify ShotPilot training data construction and shared implementation settings (Sections~4 and~5.1). \cref{app:results,app:qualitative} report additional quantitative comparisons, ablation studies, and failure cases with evaluation scope (Sections~5.2 and~5.3). As in Section~5.1 of the main paper, we refer to Qwen3.5-35B-A3B as the small LLM and Qwen3.5-397B-A17B as the strong MLLM in data construction. When either model is the judge, we use its name.

\section{ShotPath-Bench construction}
\label{app:benchmark}

Complementing Section~3.1 of the main paper, this section details how the source videos were retrieved, how frames were processed into before-after pairs, and how the benchmark is separated from the training data.

\subsection{Search queries and source videos}
\begin{figure*}[!tp]
\centering
\includegraphics[width=0.96\textwidth]{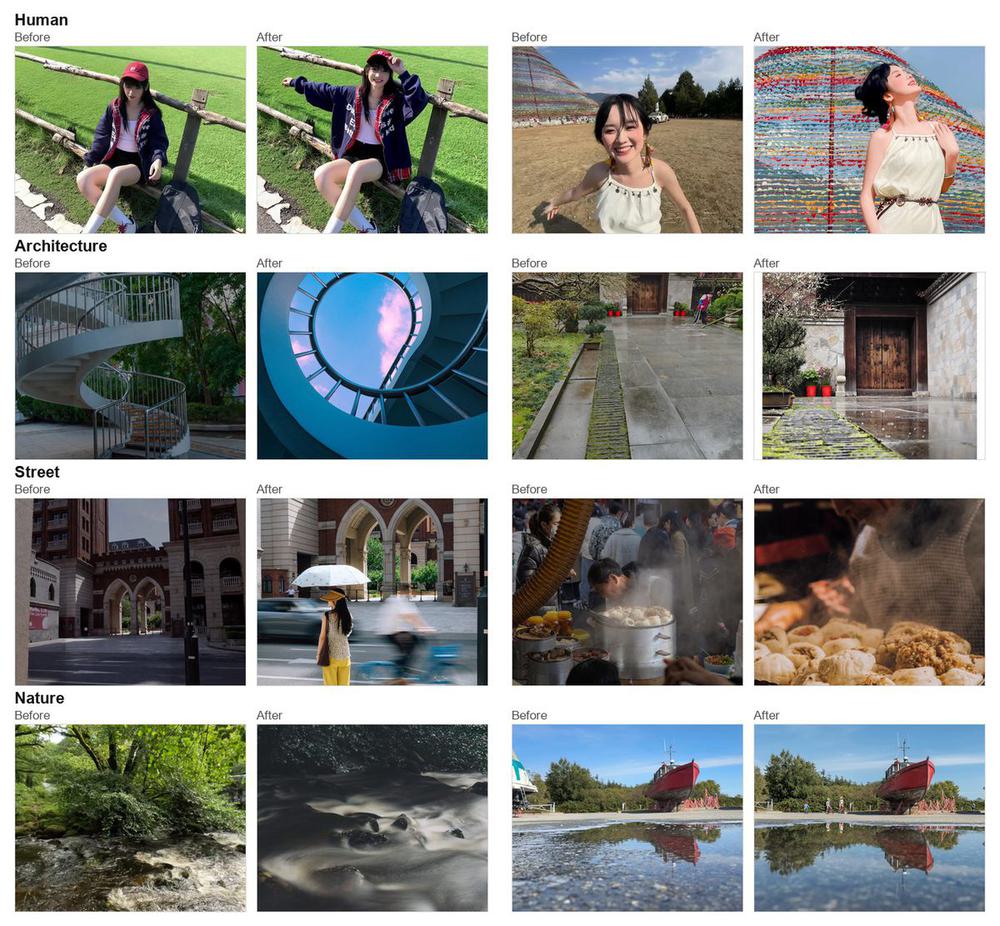}
\caption{Examples from the four scene categories in ShotPath-Bench. Two before-after image pairs are shown for each category.}
\label{fig:supp:gallery_4scenes}
\end{figure*}

\cref{fig:supp:gallery_4scenes} shows examples from each scene category. The newly collected pairs come from professional tutorials and first-person point-of-view (POV) shooting videos on YouTube, Douyin, and Xiaohongshu.

\vspace{3pt}
\noindent\textbf{Video retrieval queries and platform distribution.} On Chinese short-video platforms (Douyin and Xiaohongshu), we follow the contrastive retrieval strategy of AesFormer~\cite{ref43} and extend it with scene-specific composition queries such as \emph{``What I see vs.\ what I shoot''}, \emph{``photographic eye''}, \emph{``photography composition tutorial''}, and \emph{``re-framing / photo rescue''}. On YouTube, reverse-lookup analysis of the 336 indexed source video titles confirms that \emph{photography} appears in $94.6\%$ ($318/336$) and \emph{POV} appears in $82.7\%$ ($278/336$). The initial collection contained 3,503 candidate image pairs from 336 YouTube videos and 1,305 candidate image pairs from 406 Douyin videos and Xiaohongshu posts. After removing invalid and low-quality pairs, 2,910 pairs from 685 source videos are retained. \cref{tab:supp:video_queries} summarizes the query families and source video distribution across platforms.

\begin{table*}[!tp]
\centering
\caption{Search terms and source video counts by platform.}
\label{tab:supp:video_queries}
\footnotesize
\renewcommand{\arraystretch}{1.08}
\setlength{\tabcolsep}{4pt}
\begin{tabularx}{\textwidth}{@{}>{\raggedright\arraybackslash}p{0.27\textwidth}|c|>{\raggedright\arraybackslash}X@{}}
\toprule
\textbf{Platform and query family} & \textbf{Videos (Share)} & \textbf{Representative search terms} \\
\midrule
\rowcolor{black!4}\multicolumn{3}{c}{\textbf{YouTube}} \\
\specialrule{0.35pt}{1pt}{1pt}
POV / First-person shooting & 273 (81.2\%) & \emph{POV photography}, \emph{photography POV}, \emph{GoPro POV photography} \\
\quad -- Street photography & 79 (23.5\%) & \emph{POV street photography}, \emph{street photography POV}, \emph{night street POV} \\
\quad -- Landscape photography & 73 (21.7\%) & \emph{POV landscape photography}, \emph{landscape photography POV} \\
\quad -- Nature / Forest / Mountain & 60 (17.9\%) & \emph{POV nature photography}, \emph{winter forest POV}, \emph{mountain POV} \\
\quad -- Architecture / Urban & 14 (4.2\%) & \emph{urban / architecture / city walk POV photography} \\
Tutorials \& Composition tips & 22 (6.5\%) & \emph{photography composition tips}, \emph{ways to photograph landscapes} \\
Eye vs.\ Camera / Before-After & 10 (3.0\%) & \emph{what I see vs what my camera sees}, \emph{before vs after photography} \\
\midrule
\rowcolor{black!4}\multicolumn{3}{c}{\textbf{Douyin and Xiaohongshu}} \\
\specialrule{0.35pt}{1pt}{1pt}
Douyin & 263 videos & \emph{Before vs.\ after shooting}, \emph{first-person portrait / street / architecture tutorial} \\
Xiaohongshu & 143 posts & \emph{What I see vs.\ what I shoot}, \emph{photographic eye}, \emph{subtractive composition} \\
\bottomrule
\end{tabularx}
\end{table*}

\subsection{Frame processing, occlusion editing, and geometric calibration}

\begin{figure*}[!tp]
\centering
\footnotesize
\setlength{\tabcolsep}{2pt}
\begin{tabular}{ccc}
\textbf{(a) Raw POV source frame} & \textbf{(b) Edited region \& feathered $\alpha$ inset} & \textbf{(c) Mask-composited inpainting} \\
\includegraphics[width=0.30\linewidth]{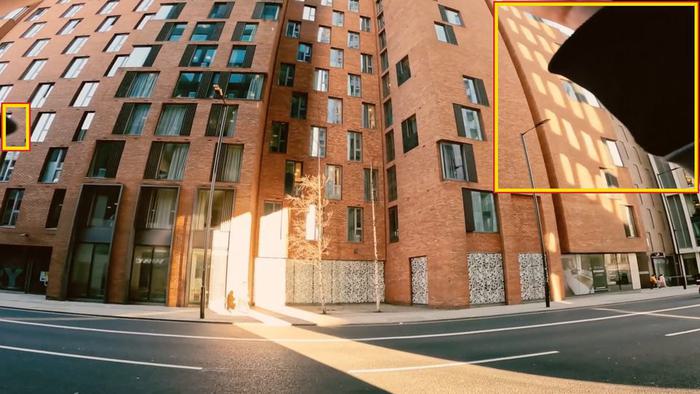} &
\includegraphics[width=0.30\linewidth]{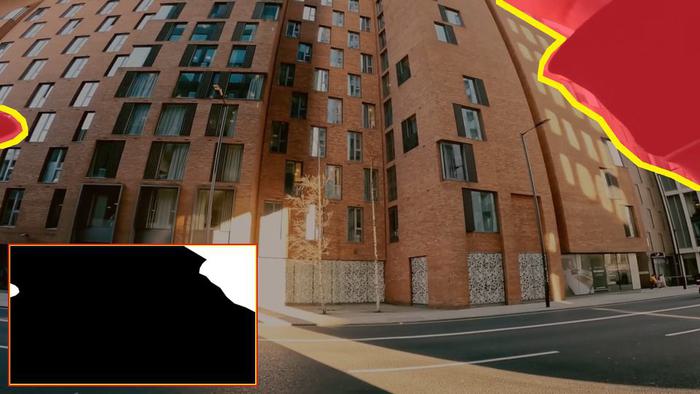} &
\includegraphics[width=0.30\linewidth]{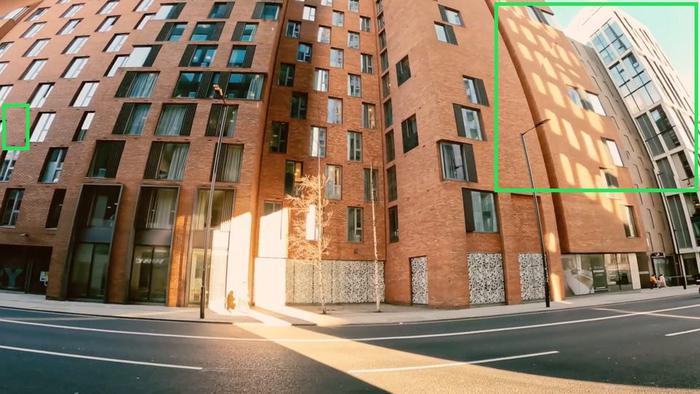} \\
\multicolumn{3}{p{0.93\linewidth}}{\scriptsize \textbf{Architecture example.} The mask covers the arm at the upper right and camera equipment at the left. Image editing restores the building facade.} \\[2pt]
\includegraphics[width=0.30\linewidth]{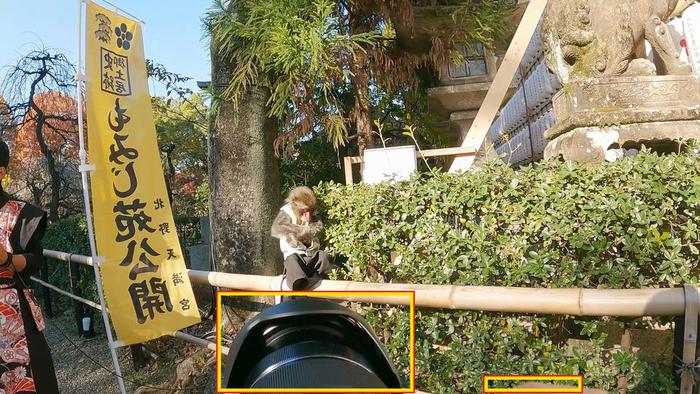} &
\includegraphics[width=0.30\linewidth]{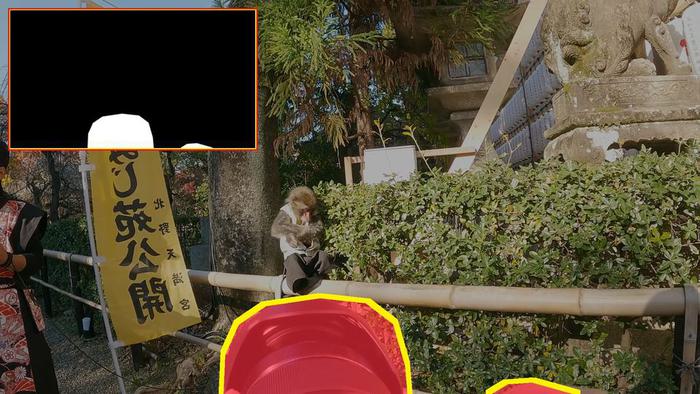} &
\includegraphics[width=0.30\linewidth]{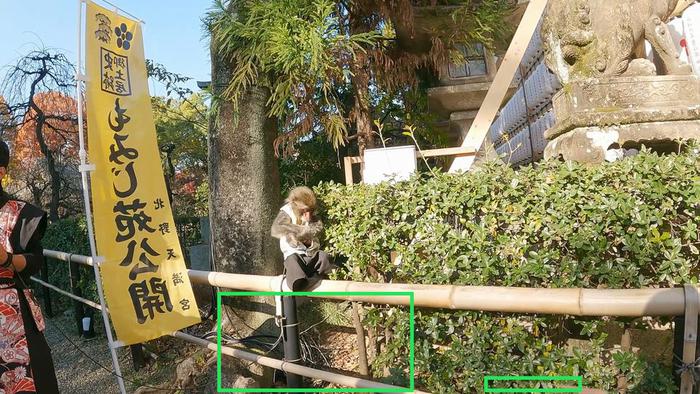} \\
\multicolumn{3}{p{0.93\linewidth}}{\scriptsize \textbf{Nature example.} The mask covers the camera lens and hands in the foreground. Image editing restores the pavement and bamboo railing.}
\end{tabular}

\vspace{3pt}
\begin{tabular}{cccc}
\textbf{(d) Bridge before} & \textbf{(e) Bridge after} & \textbf{(f) Street before} & \textbf{(g) Street after} \\
\includegraphics[width=0.225\linewidth]{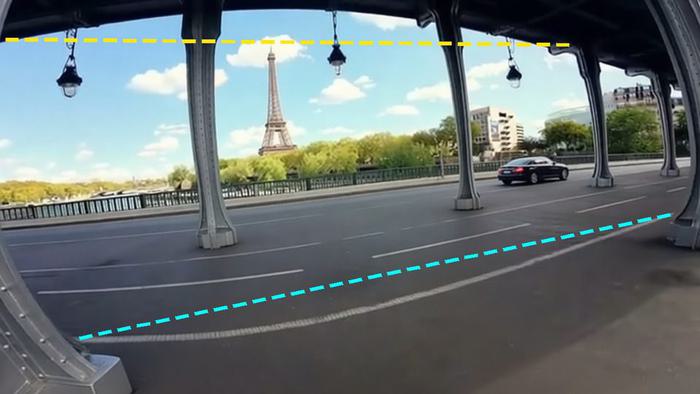} &
\includegraphics[width=0.225\linewidth]{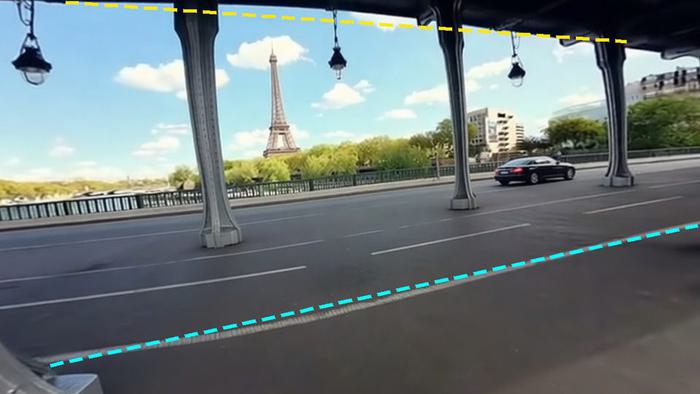} &
\includegraphics[width=0.225\linewidth]{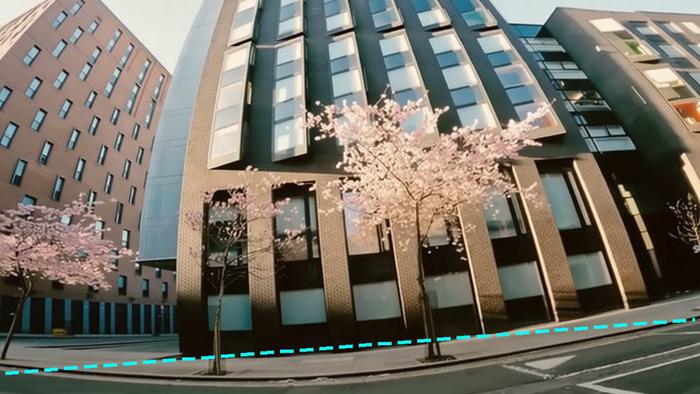} &
\includegraphics[width=0.225\linewidth]{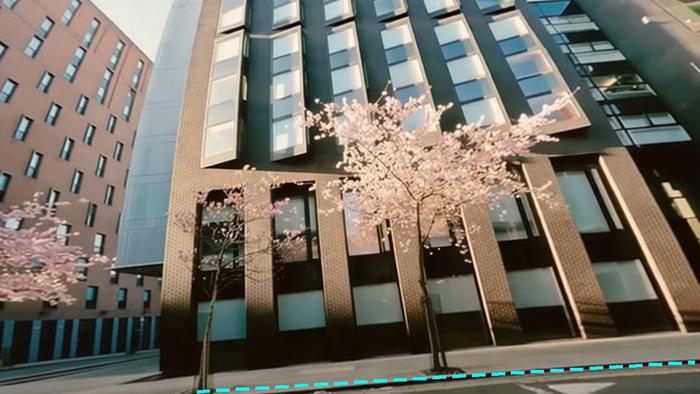} \\
\multicolumn{2}{p{0.46\linewidth}}{\scriptsize \textbf{Bridge example.} Bowed lane line \& girder vs.\ straight chords.} &
\multicolumn{2}{p{0.46\linewidth}}{\scriptsize \textbf{Street example.} The curb is straightened. RMS decreases from $1.78\%$ to $0.58\%$.}
\end{tabular}
\caption{Examples of video-frame processing. Panels \textbf{a--c} show occlusion removal, with the edited regions marked in red and the blending mask shown in the inset. Panels \textbf{d--g} show distortion correction. Dashed yellow and cyan lines indicate straight reference lines for assessing the correction.}
\label{fig:supp:cleanup_pipeline}
\end{figure*}

\vspace{3pt}
\noindent\textbf{Locating clean frames.} Long POV videos interleave shooting with walking, spoken commentary, and changes of location. Annotators mark the corresponding shooting timestamps, and we extract several frames within $[t-1\text{s},t+2\text{s}]$. They then check that the pair is the same scene and that the after frame shows a clear photographic improvement.

\vspace{3pt}
\noindent\textbf{Four-stage post-processing pipeline.} Raw video frames frequently contain presentation borders, on-screen subtitles, recording equipment (e.g., hands, camera body, or lens barrel in POV footage), and wide-angle barrel distortion. To ensure that visual differences between $I_b$ and $I_a$ reflect genuine photographic adjustments rather than video artifacts, we use a four-stage pipeline. Occlusion removal and geometric calibration are the two post-processing steps in Section~3.1; frame extraction and presentation-boundary cropping precede them:
\begin{enumerate}
    \item \textbf{Timestamp-aligned high-definition frame extraction.} For each annotated shooting unit, we resolve the highest-available stream ($\ge 720\text{p}$, up to $1080\text{p}$) via \texttt{yt-dlp} and use FFmpeg to extract clips around $[t-1\text{s}, t+2\text{s}]$ for clean, aligned before-after frame selection.
    \item \textbf{Presentation boundary extraction.} When $I_a$ is displayed inside a video frame with black bars, shadows, or parameter panels, a two-stage VLM gate (the small LLM, followed by dual-image verification with the strong MLLM) locates the tight photograph boundary and snaps crop edges to local pixel-contrast maxima while forbidding internal compositional re-cropping.
    \item \textbf{Mask-composited occlusion removal.} For frames containing subtitles or POV recording equipment, Qwen-Image-Edit inpaints those regions. To prevent altering exposure, color, or sharpness outside the edited region, we build a feathered alpha mask via a $9\times 9$ max filter and Gaussian blur ($\sigma=1$) and composite the edit back onto the raw frame:
    \begin{equation}
    \begin{aligned}
        I_{\text{clean}} &= \alpha \odot I_{\text{edit}} + (1 - \alpha) \odot I_{\text{raw}}, \\
        \text{s.t.}\quad &\| (I_{\text{clean}} - I_{\text{raw}})\odot \mathbb{I}(\alpha = 0) \|_1 = 0.
    \end{aligned}
    \end{equation}
    Every accepted edit is program-verified to modify zero pixels outside $\alpha$.
    \item \textbf{Radial geometric calibration.} To mitigate wide-angle POV barrel distortion without altering perspective or intentional roll, we apply an inverse division-model radial mapping centered at $\mathbf{c} = (W/2, H/2)$ with scale $s = \max(W, H)/2$:
    \begin{equation}
        r_u = \frac{r_d}{1 + k_1 r_d^2}, \qquad k_1 \in \{-0.04, -0.08, -0.16, -0.24\}.
    \end{equation}
    After bicubic remapping, a 25-step binary search extracts the largest inscribed valid rectangle, and reviewers select the minimal $k_1$ that straightens bowed architectural edges or curbs.
\end{enumerate}

\cref{fig:supp:cleanup_pipeline} visualizes both mask-composited occlusion removal (top two rows) and radial distortion calibration (bottom row).

\subsection{Separation from training data}
To prevent near-duplicate leakage from re-encoded or adjacent video frames between the training pool and ShotPath-Bench, we encode all unique training and evaluation images with CLIP ViT-B-32 and flag cross-split matches for review using a cosine similarity threshold of $0.88$. All training pairs sharing the same source shooting unit, adjacent frames, or derived crops with any ShotPath-Bench pair are removed (275 pairs excluded). After filtering, the maximum cross-split cosine similarity between before images is $0.8935$ ($0$ pairs $\ge 0.90$), and manual inspection of all 15 pairs in $[0.88, 0.90)$ confirms that they originate from distinct videos and locations.

\FloatBarrier
\onecolumn
\section{Evaluation protocol and validation}
\label{app:evaluation}

Building on the benchmark pairs in \cref{app:benchmark}, this section details the evaluation protocol in Sections~3.2 and~3.3 of the main paper. It provides the shared scoring rubric, judge prompt, and blind expert review setting, followed by the controlled-experiment construction, examples, and text-threshold check.

\subsection{Image-pair scoring rubric and judge prompt}
ShotPath-Bench evaluates open-ended photographic guidance against the before-after image pair on three criteria: \textbf{Direction}, \textbf{Specificity}, and \textbf{Actionability}, each scored on $\{0, 1, 2\}$. \cref{tab:supp:rubric} defines the scoring rubric, and the prompt box below specifies the instruction protocol supplied to the image-pair MLLM judge (Qwen3.5-397B-A17B by default, and GPT-5.5 as the secondary judge) at temperature $0$ with thinking disabled. The inputs are the before image, the after image, and the candidate guidance. The Expert column in Table~2 of the main paper uses this rubric on a selected subset of 100 pairs. Twelve aesthetics-trained experts scored that subset. The scored guidance was presented in shuffled order. The review was blind, and model identity was hidden. On the 18 models in that table, the model-level means of these scores and of Qwen3.5-397B-A17B, both computed on the same 100 pairs, have Spearman rank correlation $\rho = 0.864$.

\begin{table}[H]
\centering
\caption{Scoring criteria for Direction, Specificity, and Actionability. Each criterion is rated from 0 to 2.}
\label{tab:supp:rubric}
\footnotesize
\renewcommand{\arraystretch}{1.15}
\setlength{\tabcolsep}{6pt}
\begin{tabularx}{\textwidth}{@{}>{\centering\arraybackslash}p{0.06\textwidth}XXX@{}}
\toprule
\textbf{Score} & \textbf{Direction} & \textbf{Specificity} & \textbf{Actionability} \\
\midrule
2 & Same visible target and same signed outcome & Concrete object or region and concrete extent of change & Directly executable shooting, editing, or framing guidance \\
1 & Partial match; target or outcome incomplete or ambiguous & Only the target or extent of change is concrete & Actionable but underspecified guidance \\
0 & Wrong target or region, opposite direction, or a different outcome & Generic guidance without a concrete target or extent of change & Description or evaluation without a requested change \\
\bottomrule
\end{tabularx}
\end{table}

\begin{promptbox}{ShotPath-Bench Image-Pair Judge Prompt}
You are the image-pair judge. You decide whether one piece of photography advice matches the change from the before image to the after image.\par
Input. The before image, the after image, and the candidate advice.\par
Protocol. Score Direction, Specificity, and Actionability from 0 to 2. Direction is 2 for the same visible target and the same signed outcome, 1 for a partial match whose target or outcome is incomplete or ambiguous, and 0 for the wrong target or region, the opposite direction, or a different outcome. Specificity is 2 when both the object or region and the extent of change are concrete, 1 when only one of them is concrete, and 0 when the advice is generic. Actionability is 2 when the advice is a directly executable shooting, editing, or framing step, 1 when that step is underspecified, and 0 when the text describes or evaluates without requesting a change.\par
Return only JSON:\par
\{"direction": 0, "specificity": 0,\newline
"actionability": 0, "rationale": "..."\}
\end{promptbox}
\label{tab:supp:judge_prompt}

\vspace{3pt}
\noindent\textbf{Effect of joint scoring.} Direction, Specificity, and Actionability are scored either in one call or in three calls on ShotPilot-Q (8B). Across 20,000 paired bootstrap resamples, the two protocols yield a Pearson correlation of $r = 0.794$ ($95\%$ CI $[0.665, 0.892]$) and $80.0\%$ exact agreement on Direction. Exact agreement on Specificity and Actionability exceeds $90.0\%$. Joint scoring matches per-criterion scoring and reduces the judge calls from three to one.

\subsection{Controlled reference experiment construction and examples}

\vspace{3pt}
\noindent\textbf{Controlled experiment construction.} The 200 image pairs contain 49 architecture, 50 nature, 51 human, and 50 street examples. The tested adjustments cover framing, subject, focus, exposure, and camera position, with 68, 37, 36, 35, and 24 examples, respectively. Following Section~3.3 of the main paper, each pair contains two visible adjustments, one designated as the tested adjustment. Matching guidance follows its direction, while opposite guidance reverses it. The full reference states both adjustments, and the missing reference omits the tested adjustment. The detailed reference specifies the direction of the tested adjustment, while the vague reference names the adjustment without its direction.

The strong MLLM first inspects both photographs and marks the changes. It records one tested adjustment, the opposite direction of that adjustment, and one separate adjustment whose wording leaves the tested result open. It also records what each photograph shows, a purpose for each direction, and a wording of the tested adjustment that leaves the direction open. The small LLM then writes the matching and opposite guidance from those two marked actions. It receives text only, and the two actions are supplied in either order. The full reference joins the separate adjustment with the tested adjustment, and the missing reference retains the separate adjustment. The detailed reference is the tested adjustment, and the vague reference is its direction-free wording. Joining these marked fields is not another model call. \cref{tab:supp:controlled_pipeline} lists the two calls.

\begin{table}[H]
\centering
\caption{The two calls that construct the controlled-experiment texts. Reference texts are joined from the marked fields.}
\label{tab:supp:controlled_pipeline}
\footnotesize
\renewcommand{\arraystretch}{1.12}
\setlength{\tabcolsep}{3pt}
\begin{tabularx}{\columnwidth}{@{}>{\raggedright\arraybackslash}p{0.34\columnwidth}|>{\raggedright\arraybackslash}X@{}}
\toprule
\textbf{Step} & \textbf{Input} \\
\midrule
Change marking & Before and after photographs. \\
Guidance writing & The two marked actions and their purposes. \\
\bottomrule
\end{tabularx}
\end{table}

\begin{promptbox}{Controlled-Experiment Change Marking}
You are the change marker for one before-after pair. You mark the visible adjustments for a controlled photography example.\par
Input. The before photograph and the after photograph.\par
Protocol. Select two distinct adjustments supported by the change. For the tested adjustment, name the objects and one signed operation. The separate adjustment addresses a different photographic property, so a reference that states only that adjustment leaves the tested result open. The aspects are framing, camera position, subject, focus, and exposure. Camera position uses visible spatial relationships, and subject includes subject choice, pose, and timing. Write each adjustment as a concise practical instruction and describe what each photograph shows. Write the opposite operation for the tested adjustment, with a plausible purpose for each direction, and a wording of the tested adjustment that leaves the direction open.\par
Return JSON with objects, aspect, separate\_adjustment, tested\_adjustment, opposite\_adjustment, vague\_adjustment, tested\_purpose, opposite\_purpose, evidence\_separate, evidence\_tested, and supported. Each evidence field records the before observation and the after observation. When two distinct changes cannot be established, set supported to false and describe the uncertainty.
\end{promptbox}

\begin{promptbox}{Controlled-Experiment Guidance Writing}
You are the guidance writer. You write two concise photography-guidance actions from two marked action-and-purpose briefs.\par
Input. Text only. The two briefs may arrive in either order.\par
Protocol. Preserve each assigned action, target, and direction. Use only the supplied entities and facts, and express each photographic purpose naturally. Each action is one or two sentences and stays under 45 words.\par
Return JSON \{"first":"one or two sentences","second":"one or two sentences"\}.
\end{promptbox}

\vspace{3pt}
\noindent\textbf{Reference and candidate examples.} \cref{tab:supp:controlled_examples} shows two examples from the controlled experiments. The omitted-adjustment experiment uses the Full reference and Missing reference. The vague-direction experiment uses the Detailed reference and Vague reference, each describing only the tested adjustment. The guidance texts are unchanged across reference conditions.

\begin{table}[!htbp]
\centering
\caption{Examples of references and candidate guidance for the controlled experiments. Full and Missing references test omission. Detailed and Vague references test adjustment direction. Matching and Opposite guidance describe the correct and reversed directions, respectively.}
\label{tab:supp:controlled_examples}
\footnotesize
\renewcommand{\arraystretch}{1.12}
\setlength{\tabcolsep}{4pt}
\begin{tabularx}{\textwidth}{@{}>{\raggedright\arraybackslash}p{0.12\textwidth}|>{\hsize=1.35\hsize\linewidth=\hsize\raggedright\arraybackslash}X|>{\hsize=0.65\hsize\linewidth=\hsize\raggedright\arraybackslash}X@{}}
\toprule
\multicolumn{1}{c|}{\textbf{Aspect}} & \multicolumn{1}{c|}{\textbf{Reference}} & \multicolumn{1}{c}{\textbf{Candidate guidance}} \\
\midrule
\textbf{Focus} & \textbf{Full reference.} Ask the woman to lower one arm and hold the other hand beside the flower in her hair. Keep the subject sharp and the foreground yellow flowers out of focus. \newline \textbf{Missing reference.} Ask the woman to lower one arm and hold the other hand beside the flower in her hair. \newline \textbf{Detailed reference.} Keep the subject sharp and the foreground yellow flowers out of focus. \newline \textbf{Vague reference.} Adjust the focus relationship between the subject and foreground yellow flowers. & \textbf{Matching guidance.} Keep the subject sharp and the foreground yellow flowers out of focus. \newline \textbf{Opposite guidance.} Keep both the subject and the foreground yellow flowers in focus. \\
\midrule
\textbf{Camera position} & \textbf{Full reference.} Tilt the camera to correct the perspective, making the vertical lines of the background building appear straight and upright. Photograph the subject from a low camera height. \newline \textbf{Missing reference.} Tilt the camera to correct the perspective, making the vertical lines of the background building appear straight and upright. \newline \textbf{Detailed reference.} Photograph the subject from a low camera height. \newline \textbf{Vague reference.} Adjust camera height relative to the subject. & \textbf{Matching guidance.} Photograph the subject from a low camera height. \newline \textbf{Opposite guidance.} Photograph the subject from a high camera height. \\
\bottomrule
\end{tabularx}
\end{table}

\vspace{3pt}
\noindent\textbf{Effect of the text-pass threshold.} Table~1 of the main paper uses $C \ge 1$ and $P \ge 1$. With the text-judge threshold raised to $C \ge 1$ and $P = 2$, both judges still accept $0/200$ matching candidates with Missing references, and nearly as many opposite candidates as matching candidates under Vague references ($137/200$ vs.\ $144/200$ for Qwen3.5-397B-A17B; $81/200$ vs.\ $86/200$ for GPT-5.5). Under Full references they accept $12/200$ and $1/200$ matching candidates. The omission and vague-direction failures remain.

\FloatBarrier
\section{Training data construction}
\label{app:construction}

Turning from evaluation to ShotPilot training (Sections~4.1 and~4.2 of the main paper), this section specifies how the two training sets are constructed: first Evidence-Problem-Action (EPA) supervision for Stage~1, and then Pair-Grounded Preference Construction (PGPC) for Stage~2.

\subsection{Evidence-Problem-Action supervision}
Comment filtering and rewriting produce 5,199 EPA examples, of which 3,377 come from DPC-Captions~\cite{ref13} and 1,822 from RPCD~\cite{ref14}. The five aspects are framing, camera position, subject, focus, and exposure, as in Section~4 of the main paper. The small LLM filters the comments. The strong MLLM generates and verifies the EPA guidance. \cref{tab:supp:epa_prompts} summarizes the task and input of each step.

\begin{table}[H]
\centering
\caption{Tasks and inputs for EPA data construction, from comment filtering to guidance generation and visual review.}
\label{tab:supp:epa_prompts}
\footnotesize
\renewcommand{\arraystretch}{1.12}
\setlength{\tabcolsep}{4pt}
\begin{tabularx}{\textwidth}{@{}>{\raggedright\arraybackslash}p{0.17\textwidth}|>{\raggedright\arraybackslash}X|>{\raggedright\arraybackslash}X@{}}
\toprule
\textbf{Step} & \textbf{Task} & \textbf{Input} \\
\midrule
\textbf{1. Comment filtering} &
Keep a comment when it states a photographic problem and an improvement in framing, camera position, subject, focus, or exposure. &
The comments written for one photograph. \\
\midrule
\textbf{2. EPA generation} &
Rewrite each retained comment into Evidence, Problem, and Action. Framing covers the 2D crop. Camera position covers a 3D move. Subject covers pose, expression, gaze, or moment. Focus covers sharpness, depth of field, and motion blur. Exposure covers brightness, color, and white balance. &
The photograph and the retained comments. \\
\midrule
\textbf{3. Visual verification} &
Keep an entry when its Evidence is visible, its Problem and Action agree, framing remains a 2D crop, and camera position remains a 3D move. Rewrite an entry that fails one of these checks. &
The photograph and the candidate Evidence, Problem, and Action entries. \\
\bottomrule
\end{tabularx}
\end{table}

\newcommand{\epaaspects}{%
Framing is the 2D crop of this photograph. It covers cropping tighter, trimming an edge, removing edge clutter, including more of the scene, showing a part the frame cuts off, adding space, straightening, leveling, shifting the subject inside the frame, and changing the aspect or orientation of the crop.\par
Camera position is the camera in 3D space. It has two signed axes, and the two may point in opposite directions. camera\_translate is where the camera body goes: left or right slides it, closer or back moves it toward or away from the subject, raise or lower changes its height, and orbit\_left or orbit\_right walks around the subject. camera\_aim is where the lens points after that move: left, right, up, down, or at\_subject. at\_subject keeps the lens on the subject. When both axes are set, the action names both. When the photograph does not support both signs, the camera action and both camera fields are null, and the 2D change is written as framing.\par
Subject is the person, animal, or object being photographed. It covers pose, body angle, expression, gaze, hands, arms, moving the subject, waiting for a moment, interaction, hair, wardrobe, and a prop on the subject.\par
Focus is sharpness. It covers the focus plane, missed focus, sharpening, a deeper or shallower depth of field, freezing or showing motion, a tripod, denoising, focus stacking, and single-point autofocus.\par
Exposure is the light on the photograph. It covers brightening or darkening, recovering highlights, lifting shadows, fill, flash, a reflector, softening the light, changing the time or direction of the light, contrast, white balance, saturation when color is the issue, bracketing, and local dodge and burn.\par
}

\begin{promptbox}{EPA Comment Filtering}
You are the comment filter for one photograph. You decide which comments identify a photographic problem and suggest an improvement. You do not write Evidence, Problem, or Action. A later stage writes that supervision from the photograph and the comments you keep.

Input. The comments written for that photograph. Each comment is tagged with a comment\_id.

The five aspects are:

\epaaspects
Keep a comment that identifies a problem and suggests an improvement in one of these aspects. Drop a comment that states neither a problem nor an action, including general praise, voting, luck-only remarks, social chat, and a score with no critique. When a comment mixes a photographic observation with unrelated boilerplate, keep it and place the unrelated part in denoise\_note.

Give the set one verdict. Use keep when at least one comment is kept and the kept comments do not recommend opposite actions on the same axis. Use conflict\_pool when two or more kept comments do. Use off\_task when every comment is dropped. Adjustments on different axes are not a conflict. Noting both blown highlights and dark shadows is not a conflict. The absence of a suggestion is not the opposite of that suggestion.

Copy each comment\_id into items, cover every input id, and partition those ids between kept\_ids and dropped\_ids.

Return JSON only:

\{"verdict":"keep|conflict\_pool|off\_task","praise\_present":true,\newline
"items":[\{"id":0,"decision":"keep|drop",\newline
"role":"praise|critique|mixed|off\_task","denoise\_note":""\}],\newline
"kept\_ids":[0],"dropped\_ids":[],\newline
"conflicts":[\{"axis":"crop|exposure|distance|dof|other","ids":[0,1],"why":"short"\}],\newline
"reason":"one sentence"\}
\end{promptbox}

\begin{promptbox}{EPA Generation}
You are the EPA writer for one photograph. You write Evidence, Problem, and Action supervision from the photograph and the comments the filter kept.

Input. The photograph and the kept comments.

The comments are priors: they say what to look for. They are not the evidence. A prior may paraphrase the relevant comment. The evidence is written from the photograph, in the third person and the present tense: objects, edges, light, pose, and sharpness. A dimension with no issue still describes the visible state. When a prior is not visible, the evidence states what is there and the action is null. Praise of a visible quality stays praise, with a null problem and a null action. Each dimension has one action, and that action is a photography instruction for its own aspect. A comment that mixes two aspects is split across those aspects. A dimension with no valid action has a null action.

The five aspects are framing, camera position, subject, focus, and exposure, with the definitions in the comment-filtering instruction above.

Include all five dimensions in that order. On framing, subject, focus, and exposure, camera\_translate and camera\_aim are null. On camera position they are filled whenever the action is not null, and both may be set at once.

Return JSON only:

\{"dimensions":[\{"dimension":"framing|camera\_position|subject|focus|exposure",\newline
"prior":"comment hint or null","evidence":"one visible sentence",\newline
"problem":"one sentence or null","action":"one in-family action or null",\newline
"camera\_translate":"left|right|closer|back|raise|lower|orbit\_left|orbit\_right|null",\newline
"camera\_aim":"left|right|up|down|at\_subject|null"\}]\}
\end{promptbox}

\begin{promptbox}{EPA Visual Verification}
You are the visual reviewer for one EPA annotation. You compare it with the photograph and keep it, rewrite it, or quarantine it. An action is a photography instruction for reshooting, cropping, posing, or exposing. Keep an instruction that the photograph supports. Do not reject it for describing a change that is not yet in the photograph.

Input. The photograph and the candidate Evidence, Problem, and Action entries.

The five aspects are framing, camera position, subject, focus, and exposure, with the definitions in the comment-filtering instruction above.

Keep the entry when the evidence, problem, and action are visible and consistent and each action stays in its aspect. Rewrite when the wording is slightly ungrounded, the action offers alternatives, the action belongs on another aspect while the fact is visible, or the evidence restates a comment. Replace that evidence with what the photograph shows, and leave the prior out of the corrected EPA. Quarantine when the claim contradicts the photograph, is not visible, or the directions conflict and cannot be repaired from the photograph.

A crop stays on framing, and both camera fields are then null. Sharpness and depth of field stay on focus. A dimension that praises a visible quality and has a null action is valid. When the verdict is rewrite, clean\_epa uses the same structure as the input, keeps each action in its aspect, and records camera\_translate and camera\_aim separately.

Return JSON only:

\{"verdict":"keep|rewrite|quarantine","reason":"short","unsupported":[],"clean\_epa":null\}
\end{promptbox}

\begin{figure}[H]
\centering
\footnotesize
\setlength{\tabcolsep}{8pt}
\begin{tabular}{cc}
\includegraphics[height=4.2cm,keepaspectratio]{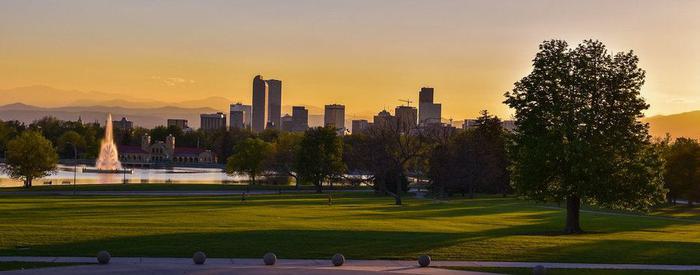} &
\includegraphics[height=4.2cm,keepaspectratio]{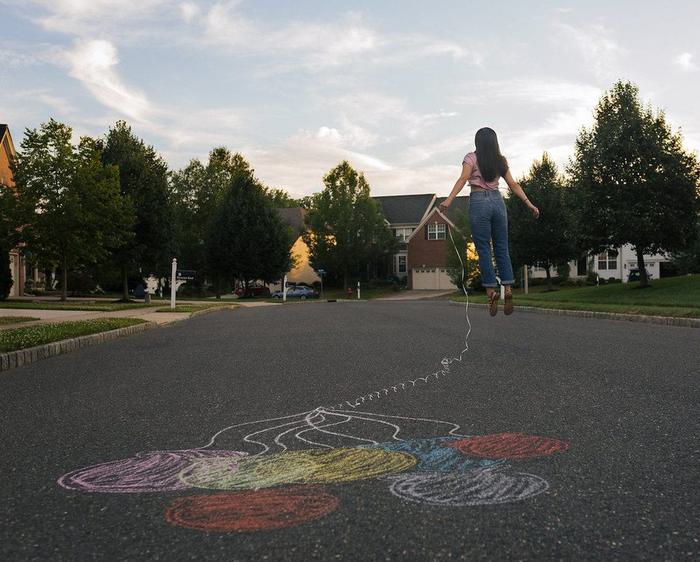} \\
\textbf{(a) Exposure example} & \textbf{(b) Focus example}
\end{tabular}
\caption{Source photographs for the two RPCD examples of EPA construction. Images are reproduced without modification. \textbf{(a)} \href{https://www.flickr.com/photos/147549044@N02/34054245443/}{Lonni Besan\c{c}on, \emph{Sunset on Denver from City Park}} (\href{https://creativecommons.org/licenses/by-nc-nd/2.0/}{CC BY-NC-ND 2.0}). \textbf{(b)} \href{https://www.flickr.com/photos/agbuloskevin/42945763171/}{Kevin Agbulos, \emph{Levitation photograph}} (All rights reserved).}
\label{fig:supp:epa_examples}
\end{figure}

\vspace{3pt}
\noindent\textbf{Examples of EPA construction.} \cref{fig:supp:epa_examples} and the two examples below illustrate how raw RPCD critiques are filtered and rewritten into verified EPA guidance. Each example shows the original comment and the resulting EPA guidance for one aspect.

\vspace{3pt}
\noindent\textbf{Example 1 (Exposure, \cref{fig:supp:epa_examples}a).}
\textbf{Source critique:} \emph{``I'd be curious how it looks if you went a little cooler on the white balance.''} (\href{https://www.reddit.com/r/photocritique/comments/6d4zb3/comment/di0jxln/}{Reddit}).
\textbf{Filter:} Retained as photographic critique.
\textbf{Evidence:} The entire image is cast in a heavy, monochromatic yellow-orange tone, and the sun behind the tree creates an intense, blown-out brightness.
\textbf{Problem:} The white balance is excessively warm, and the dynamic range handling has resulted in unnatural highlights.
\textbf{Action:} Cool down the white balance to reduce the yellow cast and lower the exposure or recover highlights to tame the glare.
\textbf{Review:} Retained verbatim after visual verification.

\vspace{3pt}
\noindent\textbf{Example 2 (Focus, \cref{fig:supp:epa_examples}b).}
\textbf{Source critique:} \emph{``You used too small aperture (high F/\#). We don't need to see the houses in the background in focus, it distracts form [sic] the subject. This needs a wider aperture (lower F\#, maybe F4.0) to isolate her away from the background.''} (\href{https://www.reddit.com/r/photocritique/comments/8tbo2i/comment/e17696m/}{Reddit}).
\textbf{Filter:} Retained as photographic critique.
\textbf{Evidence:} The brick house, trees, and driveway in the background are rendered with high sharpness and clarity.
\textbf{Problem:} The deep depth of field keeps the busy suburban background in focus, competing for attention with the main subject.
\textbf{Action:} Use a wider aperture (lower f-number) to blur the background houses and isolate the subject.
\textbf{Review:} Retained verbatim after visual verification.

\subsection{Pair-Grounded Preference Construction}
Following Sections~4.2 and~5.1 of the main paper, preference construction uses before images from 1,375 pairs and samples eight pieces of guidance per image, producing 2,012 preference pairs, of which 1,202 are correctness preferences and 810 are coverage preferences. None of these training pairs overlap with ShotPath-Bench.

\vspace{3pt}
\noindent\textbf{PGPC procedure.} The procedure follows Section~4.2 of the main paper. The small LLM extracts the objects, compares the guidance, and edits it. The strong MLLM annotates the image pair. To avoid a separate call for every pair among the eight samples, comparison and editing receive the object annotations and those eight guidances together, and in both presentation orders nominate the agreed preference pairs and the single-edit cases. \cref{tab:supp:pgpc_prompts} summarizes the task and input of each step.

\begin{table}[H]
\centering
\caption{Tasks and inputs for PGPC. Object annotations provide the visual basis for comparing and editing candidate guidance.}
\label{tab:supp:pgpc_prompts}
\footnotesize
\renewcommand{\arraystretch}{1.12}
\setlength{\tabcolsep}{4pt}
\begin{tabularx}{\textwidth}{@{}>{\raggedright\arraybackslash}p{0.17\textwidth}|>{\raggedright\arraybackslash}X|>{\raggedright\arraybackslash}X@{}}
\toprule
\textbf{Step} & \textbf{Task} & \textbf{Input} \\
\midrule
\textbf{1. Object extraction} &
List the objects and regions named in the responses. Use neutral noun phrases and merge synonyms. &
Eight sampled guidances for one before image. \\
\midrule
\textbf{2. Pair annotation} &
Record, for each listed object, what the before image shows and how the after image changes it. &
The before image, the after image, and the object list. \\
\midrule
\textbf{3. Guidance comparison} &
Select the response whose objects and directions agree with the annotations. Compare both orders and keep the pair when both orders agree. Label it as correctness or coverage. &
The object annotations and the eight sampled guidances. \\
\midrule
\textbf{4. Guidance editing} &
Construct a pair that differs in one span. Correcting an error produces the chosen guidance. Introducing one wrong direction or dropping one recorded change produces the rejected guidance. &
The object annotations and the eight sampled guidances. \\
\bottomrule
\end{tabularx}
\end{table}

\begin{promptbox}{PGPC Object Extraction}
You are the object extractor for one photograph. You list the objects and regions named in eight pieces of guidance.\par
Input. The eight pieces of guidance.\par
Protocol. Extract the union of the visual objects, entities, and regions they mention. Use neutral noun phrases for objects, body parts, and scene regions, and merge synonyms. Keep a short descriptor only when two objects need to be distinguished. Leave out defects, actions, goals, importance, aesthetic judgments, camera settings, composition concepts, and candidate IDs.\par
Return JSON: \{"objects":["person","sky"]\}
\end{promptbox}

\begin{promptbox}{PGPC Pair Annotation}
You are the pair annotator. For every listed object, you record what each photograph shows and the change demonstrated by the after photograph.\par
Input. The before photograph, the after photograph, and the object list. The guidance texts are not part of this input.\par
Protocol. Give an Evidence-Problem-Action analysis for every listed object, aimed at the photographic purpose demonstrated by the after photograph. An object with no demonstrated issue stays in the record, and a defect is not supplied for it. An object may still be reduced so that another subject can be emphasized; state that tradeoff. Environmental context can be worth retaining, and an alternative composition is not a defect by itself. Compare the same object or region in the two photographs. When a listed name is not visible, mark it absent or uncertain rather than assuming it is present. Read the subject and sky from the photographs: a larger subject does not by itself mean less sky. Separate a crop from a new capture, since a crop cannot reveal pixels outside the before photograph. Describe the visible change without naming an exact optical mechanism, lighting setup, or camera setting. Keep each field short.\par
Return JSON only:\newline
\{"overall\_purpose":"purpose supported by the visible changes",\newline
"objects":[\{"id":"o1","object":"listed object name",\newline
"presence\_pre":"present|absent|uncertain",\newline
"presence\_post":"present|absent|uncertain",\newline
"evidence\_pre":"visible facts","evidence\_post":"visible facts",\newline
"role":"subject|environment|distraction|context|uncertain",\newline
"problem":"issue relative to the demonstrated purpose, or no demonstrated issue",\newline
"action":"retain, emphasize, reduce, remove, reframe, or another grounded change; none if unknown",\newline
"purpose":"why this action helps",\newline
"tradeoff":"what is retained or given up, and why",\newline
"priority":"primary|secondary|none",\newline
"confidence":"clear|uncertain"\}]\}
\end{promptbox}

\begin{promptbox}{PGPC Guidance Comparison}
You are the guidance comparator. You compare the eight pieces of guidance against the object annotation and nominate preference pairs.\par
Input. The object annotation and the eight pieces of guidance. The same instruction is used in both presentation orders.\par
Protocol. Use the annotation as the evidence for this comparison. Match the object, the goal, and the signed action, rather than keyword overlap or two descriptions of the same state. Separate supported coverage, an explicit contradiction, a valid alternative, and a claim the annotation does not address. An unmentioned claim stays unverified. A valid alternative that conflicts with the annotated outcome is a difference of goal, not a factual error. Evidence in the guidance describes the before photograph: check those premises against evidence\_pre, and match the action to the annotated outcome separately. An unverified extra claim is not useful coverage. Group duplicate object entries that serve one goal.\par
Use two preference types, with no quota for either. Coverage: the two pieces of guidance are comparably correct, and one covers the main issue or an additional useful, non-redundant goal. Say in the reason whether that coverage is primary or secondary. Correctness: one piece of guidance is better grounded in the objects, or gives the annotated action and direction, including a direction conflict. The rejected guidance need not be wrong throughout.\par
Evaluate the complete guidance. Length and the number of listed items are not themselves an advantage. A preferable piece of guidance may still contain unresolved claims; name those claims. Prefer a real change in an important goal over a cosmetic difference in wording. Label all eight pieces of guidance and cover each label once. Nominate at most three pairs, or return an empty list. Keep a pair only when both orders select the same guidance.\par
Return JSON: \{"candidates":[\{"label":"A","supported\_object\_ids":[],\newline
"contradicted\_object\_ids":[],"unverified\_claims":["short"],\newline
"reason":"at most 45 words"\}],\newline
"preferences":[\{"chosen":"A","rejected":"B",\newline
"type":"coverage|correctness","evidence\_object\_ids":[],\newline
"reason":"why the whole response is preferable"\}]\}
\end{promptbox}

\begin{promptbox}{PGPC Guidance Editing}
You are the guidance editor. You edit sampled guidance so that the two versions differ by one change grounded in the annotation.\par
Input. The object annotation, the original instruction, and the eight pieces of guidance.\par
Protocol. Return at most two proposals. Each edit uses the same target, aspect, and signed direction as the annotation. An aligned paragraph elsewhere in the guidance does not ground an edit to a different paragraph.\par
Repair: choose guidance whose flawed span already discusses an annotated target and aspect, but gives the wrong direction, target, or feasibility. The rejected text is that guidance. The chosen text repairs that span and keeps its other content, detail, order, and style.\par
Degrade: choose guidance that already states a correct span for an annotated target, aspect, and signed action. The chosen text is that guidance. The rejected text changes that span to one wrong direction or one wrong target.\par
Coverage add: add one annotated goal that is absent from the chosen guidance. The other advice stays unchanged. The original guidance is rejected, and the guidance with that one goal added is chosen. Restating a goal that is already present is not additional coverage, and an omission is not a correctness error.\par
Coverage remove: remove one annotated goal that the guidance already handles. The original guidance is chosen, and the guidance with that goal removed is rejected. Both versions stay correct, and the removed goal is not still addressed elsewhere.\par
A wording change alone is not a repair. Leave the other paragraphs unchanged. Return an empty list when no single edit is supported by the annotation.\par
Return JSON: \{"proposals":[\{"mode":"repair|degrade|coverage\_add|coverage\_remove",\newline
"source\_index":1,\newline
"decisive\_dimension":"framing|camera\_position|subject|focus|exposure|other",\newline
"old":"exact original span","new":"replacement",\newline
"fault":"the one change","pair\_support":"the annotation that grounds this edit"\}]\}
\end{promptbox}

\vspace{3pt}
\noindent\textbf{Examples of PGPC.} \cref{fig:supp:pgpc_walkthrough} shows a street coverage pair, an architecture correctness pair, and a nature correctness pair. Each guidance states more than one aspect. In the coverage pair, the rejected guidance records only the crop, and the chosen guidance also states the longer exposure. In the correctness pairs, the rejected guidance reverses the change recorded by the after image. Green marks a chosen action that agrees with the after image, and red marks the rejected action that conflicts with it.

\begin{figure}[H]
\centering
\footnotesize
\setlength{\tabcolsep}{6pt}
\renewcommand{\arraystretch}{1.08}
\noindent\textbf{(a) Street, coverage.} The after image removes the foreground railing and records the traffic as light trails. The chosen guidance retains the crop and adds the longer exposure.\\[2pt]
\begin{tabular}{cc}
\textbf{Before} & \textbf{After} \\
\includegraphics[height=3.6cm]{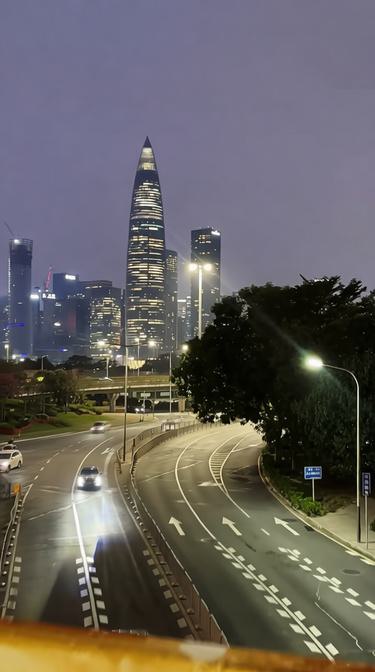} &
\includegraphics[height=3.6cm]{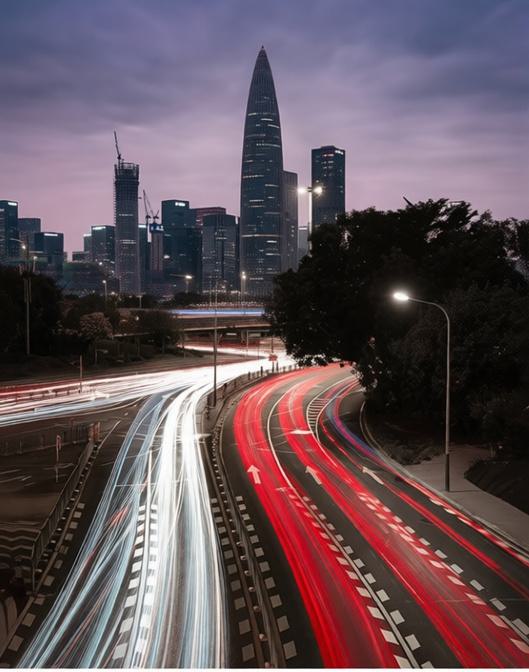}
\end{tabular}

\vspace{3pt}
\begin{tabularx}{\textwidth}{@{}>{\raggedright\arraybackslash}p{0.18\textwidth}|>{\raggedright\arraybackslash}X@{}}
\toprule
\textbf{Rejected guidance} &
\textbf{Evidence:} A dark, out-of-focus railing runs horizontally across the bottom edge of the frame, obscuring the lower curve of the road.
\textbf{Problem:} The foreground obstruction at the bottom acts as visual clutter that distracts from the leading lines of the road.
\textbf{Action:} Crop tighter to remove the bottom obstruction and focus on the road curves and buildings. \\
\midrule
\textbf{Chosen guidance} &
\textbf{Evidence:} A thick, horizontal yellow railing occupies the immediate bottom edge of the frame, obscuring the view of the road markings below.
\textbf{Problem:} The prominent foreground element acts as visual clutter rather than a framing device, distracting from the skyline.
\textbf{Action:} Crop tighter to remove the yellow railing at the bottom and reframe to center the skyscrapers more vertically.
\textbf{Evidence:} The moving cars are recorded as short, broken streaks rather than continuous trails along the road.
\textbf{Problem:} The exposure is too brief to turn the traffic into light trails.
\textbf{Action:} \textcolor{gain}{Use a tripod and a longer exposure so the moving traffic records as light trails.} \\
\bottomrule
\end{tabularx}
\phantomcaption
\end{figure}

\begin{figure}[H]
\ContinuedFloat
\centering
\footnotesize
\setlength{\tabcolsep}{6pt}
\renewcommand{\arraystretch}{1.08}
\noindent\textbf{(b) Architecture, correctness.} The after image removes the dark foreground rocks and willow and brings the pavilion forward. The chosen guidance crops that foreground and moves closer. The rejected guidance tries to recover detail in the rocks instead.\\[2pt]
\begin{tabular}{cc}
\textbf{Before} & \textbf{After} \\
\includegraphics[height=3.6cm]{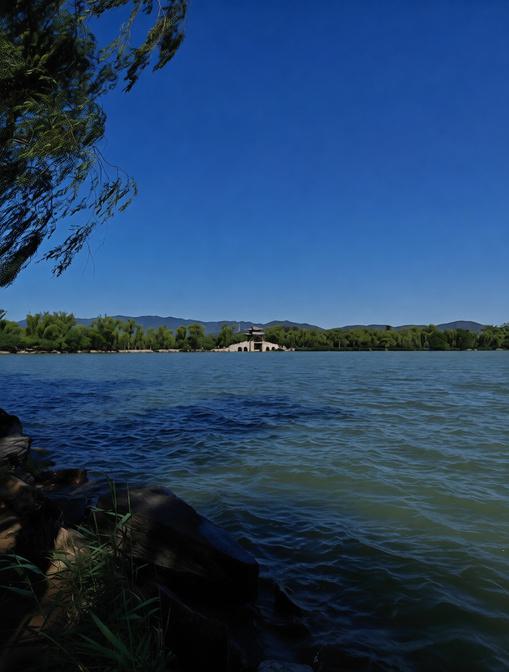} &
\includegraphics[height=3.6cm]{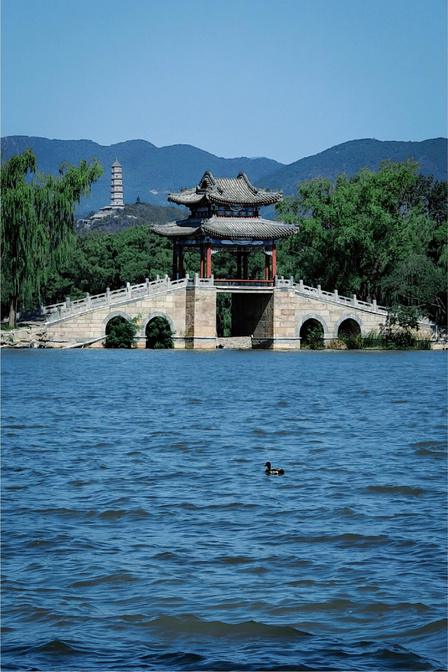}
\end{tabular}

\vspace{3pt}
\begin{tabularx}{\textwidth}{@{}>{\raggedright\arraybackslash}p{0.18\textwidth}|>{\raggedright\arraybackslash}X@{}}
\toprule
\textbf{Rejected guidance} &
\textbf{Evidence:} Dark, shadowed rocks occupy the bottom left corner and upper left edge of the frame.
\textbf{Problem:} The foreground elements are dark and potentially distracting clutter that does not contribute to the main subject.
\textbf{Action:} Crop tighter to remove the dark rock area from the bottom left and trim the overhanging leaves on the left edge.
\textbf{Evidence:} The scene is lit by bright daylight, but the rocks in the immediate foreground are rendered as deep, featureless black shadows.
\textbf{Problem:} High contrast lighting has caused significant underexposure in the shadow areas of the foreground rocks.
\textbf{Action:} \textcolor{red!70!black}{Lift the shadows or use fill flash to reveal detail in the dark foreground rocks.} \\
\midrule
\textbf{Chosen guidance} &
\textbf{Evidence:} Large, dark rocks occupy the bottom-left corner and a heavy foliage mass covers the top-left edge of the frame.
\textbf{Problem:} The foreground elements are underexposed and create a heavy visual weight that competes with the distant building.
\textbf{Action:} \textcolor{gain}{Crop tighter to remove the dark foreground rocks and foliage from the bottom-left corner.}
\textbf{Evidence:} The distant pagoda is small within the frame, surrounded by a wide expanse of water and sky.
\textbf{Problem:} The camera is positioned too far back, causing the subject to lack presence and scale.
\textbf{Action:} \textcolor{gain}{Translate the camera body closer (dolly in) towards the pagoda; aim/tilt up slightly to keep the building centered.} \\
\bottomrule
\end{tabularx}

\vspace{6pt}
\noindent\textbf{(c) Nature, correctness.} The after image lowers the viewpoint, places greater emphasis on the foreground flowers, and warms the light. The rejected guidance removes those flowers.\\[2pt]
\begin{tabular}{cc}
\textbf{Before} & \textbf{After} \\
\includegraphics[height=3.6cm]{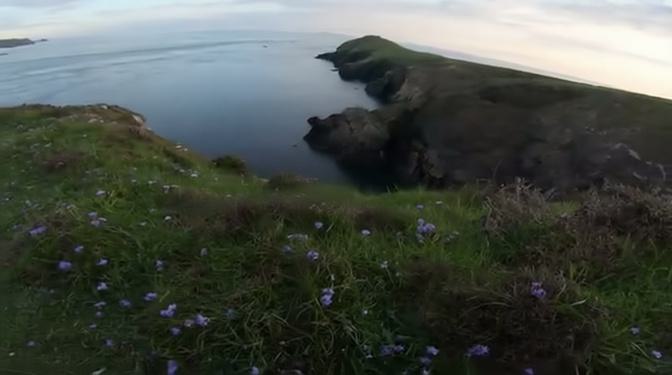} &
\includegraphics[height=3.6cm]{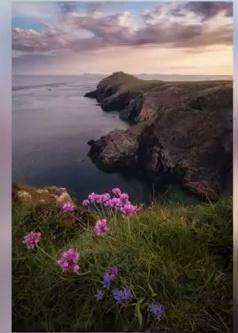}
\end{tabular}

\vspace{3pt}
\begin{tabularx}{\textwidth}{@{}>{\raggedright\arraybackslash}p{0.18\textwidth}|>{\raggedright\arraybackslash}X@{}}
\toprule
\textbf{Rejected guidance} &
\textbf{Evidence:} The horizon line tilts downward from left to right across the frame. The bottom third of the image is dominated by out-of-focus purple flowers in the grass.
\textbf{Problem:} The horizon is unlevel, and the foreground contains distracting elements that clutter the composition.
\textbf{Action:} Straighten the horizon to be horizontal and crop out the bottom section containing the flowers.
\textbf{Evidence:} The camera is positioned on a grassy slope looking down at the coastline; the lens is tilted significantly downward on the right side relative to the left.
\textbf{Problem:} The downward tilt creates an unlevel horizon.
\textbf{Action:} Aim/tilt the camera up slightly to level the horizon line.
\textbf{Evidence:} The foreground consists of green grass and scattered purple wildflowers in the immediate foreground, while the background shows a dark, rocky coastline and calm water under an overcast sky.
\textbf{Problem:} The foreground vegetation and flowers lack the visual impact and clarity needed to anchor the scene effectively.
\textbf{Action:} \textcolor{red!70!black}{Remove the immediate foreground grass and flowers to isolate the dramatic coastline as the primary subject.} \\
\midrule
\textbf{Chosen guidance} &
\textbf{Evidence:} The current frame includes a large area of distant water and sky, while the foreground grass and flowers occupy the lower portion of the image.
\textbf{Problem:} The composition places the horizon line relatively high, resulting in a lack of visual weight in the foreground.
\textbf{Action:} \textcolor{gain}{Crop tighter to remove the excess water and sky, shifting the horizon lower to emphasize the foreground flowers.}
\textbf{Evidence:} The camera is currently positioned at a standing or waist-level height, looking down at an angle where the foreground grass recedes into the mid-ground.
\textbf{Problem:} The current height minimizes the presence of the foreground flowers relative to the background cliffs.
\textbf{Action:} \textcolor{gain}{Translate body lower (crouch); aim up slightly to keep the subject in frame.}
\textbf{Evidence:} The image exhibits low contrast with a pale, washed-out sky and a cool blue cast over the water and grass.
\textbf{Problem:} The lighting is flat and dim, resulting in a lack of vibrancy and tonal separation.
\textbf{Action:} \textcolor{gain}{Increase contrast and adjust white balance to warm up the shadows and add richness to the colors.} \\
\bottomrule
\end{tabularx}
\caption{Three PGPC pairs covering street, architecture, and nature, and both coverage and correctness. Each guidance states more than one aspect. Green marks a chosen action that agrees with the after image, and red marks the rejected action that conflicts with it.}
\label{fig:supp:pgpc_walkthrough}
\end{figure}

\FloatBarrier
\twocolumn
\section{Implementation details}
\label{app:implementation}

Complementing Section~5.1 of the main paper, this section summarizes the generation, judging, and two-stage training settings shared across the models trained on the data in \cref{app:construction} and evaluated in \cref{app:results}.

\subsection{Generation and judge settings}
All base models, ArtiMuse~\cite{ref36}, and ShotPilot share the generation prompt below. The input is the before image. VENUS~\cite{ref1} uses its official setting, \emph{``Please critically analyze this image from an aesthetic perspective.''}, because that setting scores higher on ShotPath-Bench. Qwen3.5-397B-A17B judges the guidance on both benchmarks. ShotPath-Bench uses the image-pair judge prompt in \cref{app:evaluation}, and AesGuide uses its official setting. Images are resized so that the longer side is at most 640 pixels while preserving the aspect ratio.

\begin{promptbox}{ShotPath-Bench Generation Prompt}
Review this photograph as a photographer.\par
Identify the important visible photography problem(s) and provide a concise set of corresponding improvement actions. Do not present mutually exclusive alternatives.
\end{promptbox}

\subsection{Training configuration}
Both stages fine-tune the vision encoder, MLP projector, and language model under the settings in Section~5.1 of the main paper. Stage 1 uses supervised fine-tuning on the EPA examples. Stage 2 uses direct preference optimization, with the Stage 1 model as the fixed reference policy. The full procedure uses the preference pool sampled once from the Qwen3-VL-8B Stage 1 model and shared across backbones. In the training-stage ablation, \emph{w/o Stage 1} uses preferences constructed from guidance sampled by the base model.

\Needspace{0.92\textheight}
\section{Additional quantitative results}
\label{app:results}

\setlength{\intextsep}{3pt plus 1pt minus 1pt}
\setlength{\abovecaptionskip}{2pt}
\setlength{\belowcaptionskip}{0pt}

Extending Sections~5.2 and~5.3 of the main paper under the settings in \cref{app:implementation}, this section first repeats Tables~2 and~4--6 under GPT-5.5 with the same rows as the main paper. It then reports appendix-only ablations. Where an ablation is scored by both Qwen3.5-397B-A17B and GPT-5.5, the two tables appear together.

\subsection{Main comparisons under GPT-5.5}

\noindent\textbf{ShotPath-Bench.} Tables~2--6 of the main paper are scored by Qwen3.5-397B-A17B. Under GPT-5.5, every ShotPilot model exceeds its base model in Direction and Mean (\cref{tab:supp:gpt_main}).

\begin{table}[H]
\centering
\caption{Evaluation results on ShotPath-Bench corresponding to Table~2 of the main paper, judged by GPT-5.5. Mean averages the three criteria. Expert denotes human evaluation. Gains are relative to each preceding base model. Bold and underline mark the best and second-best scores within each model-scale group.}
\label{tab:supp:gpt_main}
\fontsize{6.5}{8}\selectfont
\renewcommand{\arraystretch}{1.04}
\setlength{\tabcolsep}{0.5pt}
\begin{tabularx}{\columnwidth}{@{}>{\hsize=1.50\hsize\linewidth=\hsize\raggedright\arraybackslash}X|>{\hsize=0.92\hsize\linewidth=\hsize\centering\arraybackslash}X>{\hsize=0.92\hsize\linewidth=\hsize\centering\arraybackslash}X>{\hsize=0.84\hsize\linewidth=\hsize\centering\arraybackslash}X>{\hsize=0.91\hsize\linewidth=\hsize\centering\arraybackslash}X|>{\hsize=0.91\hsize\linewidth=\hsize\centering\arraybackslash}X@{}}
\toprule
\multicolumn{1}{c|}{\textbf{Model}} & \textbf{Direction} & \textbf{Specificity} & \textbf{Actionability} & \textbf{Mean} & \textbf{Expert} \\
\midrule
\rowcolor{black!4}\multicolumn{6}{c}{\textbf{Aesthetic models}} \\
\specialrule{0.35pt}{1pt}{1pt}
VENUS (Qwen-VL-Chat)~\cite{ref1} & 1.06 & 1.24 & 1.20 & 1.17 & 0.54 \\
ArtiMuse (InternVL3-8B)~\cite{ref36} & 1.19 & 1.46 & 1.58 & 1.41 & 0.79 \\
\midrule
\rowcolor{black!4}\multicolumn{6}{c}{\textbf{8B models}} \\
\specialrule{0.35pt}{1pt}{1pt}
Qwen3-VL~\cite{ref30} & 0.96 & 1.82 & 1.99 & 1.59 & 1.34 \\
\textbf{ShotPilot-Q (ours)} & \textbf{1.54}\,{\fontsize{5.5}{6.5}\selectfont\textcolor{gain}{+0.58}} & 1.88\,{\fontsize{5.5}{6.5}\selectfont\textcolor{gain}{+0.06}} & 1.97 & \textbf{1.80}\,{\fontsize{5.5}{6.5}\selectfont\textcolor{gain}{+0.21}} & \textbf{1.56}\,{\fontsize{5.5}{6.5}\selectfont\textcolor{gain}{+0.22}} \\
\specialrule{0.35pt}{1pt}{1pt}
LLaVA-OneVision-2~\cite{ref33} & 0.68 & 1.31 & 1.65 & 1.21 & 1.26 \\
\textbf{ShotPilot-L (ours)} & \underline{1.31}\,{\fontsize{5.5}{6.5}\selectfont\textcolor{gain}{+0.63}} & \underline{1.90}\,{\fontsize{5.5}{6.5}\selectfont\textcolor{gain}{+0.59}} & 1.95 & 1.72\,{\fontsize{5.5}{6.5}\selectfont\textcolor{gain}{+0.51}} & 1.52\,{\fontsize{5.5}{6.5}\selectfont\textcolor{gain}{+0.26}} \\
\specialrule{0.35pt}{1pt}{1pt}
MiniCPM-V-4.5~\cite{ref32} & 0.97 & 1.74 & 1.87 & 1.53 & 1.35 \\
\textbf{ShotPilot-M (ours)} & 1.28\,{\fontsize{5.5}{6.5}\selectfont\textcolor{gain}{+0.31}} & \textbf{1.94}\,{\fontsize{5.5}{6.5}\selectfont\textcolor{gain}{+0.20}} & 1.96 & \underline{1.73}\,{\fontsize{5.5}{6.5}\selectfont\textcolor{gain}{+0.20}} & 1.51\,{\fontsize{5.5}{6.5}\selectfont\textcolor{gain}{+0.16}} \\
\specialrule{0.35pt}{1pt}{1pt}
InternVL3.5~\cite{ref31} & 0.98 & 1.37 & 1.65 & 1.33 & 1.26 \\
\textbf{ShotPilot-I (ours)} & 1.28\,{\fontsize{5.5}{6.5}\selectfont\textcolor{gain}{+0.30}} & 1.86\,{\fontsize{5.5}{6.5}\selectfont\textcolor{gain}{+0.49}} & 1.91 & 1.68\,{\fontsize{5.5}{6.5}\selectfont\textcolor{gain}{+0.35}} & \underline{1.54}\,{\fontsize{5.5}{6.5}\selectfont\textcolor{gain}{+0.28}} \\
\midrule
\rowcolor{black!4}\multicolumn{6}{c}{\textbf{4B models}} \\
\specialrule{0.35pt}{1pt}{1pt}
Qwen3-VL~\cite{ref30} & 0.85 & 1.54 & 1.87 & 1.42 & 1.31 \\
\textbf{ShotPilot-Q (ours)} & \underline{1.28}\,{\fontsize{5.5}{6.5}\selectfont\textcolor{gain}{+0.43}} & 1.90\,{\fontsize{5.5}{6.5}\selectfont\textcolor{gain}{+0.36}} & 1.92 & \underline{1.70}\,{\fontsize{5.5}{6.5}\selectfont\textcolor{gain}{+0.28}} & 1.50\,{\fontsize{5.5}{6.5}\selectfont\textcolor{gain}{+0.19}} \\
\specialrule{0.35pt}{1pt}{1pt}
LLaVA-OneVision-1.5~\cite{llavaov15} & 0.29 & 1.18 & 1.62 & 1.03 & 1.29 \\
\textbf{ShotPilot-L (ours)} & \textbf{1.30}\,{\fontsize{5.5}{6.5}\selectfont\textcolor{gain}{+1.01}} & \textbf{1.94}\,{\fontsize{5.5}{6.5}\selectfont\textcolor{gain}{+0.76}} & 1.99 & \textbf{1.74}\,{\fontsize{5.5}{6.5}\selectfont\textcolor{gain}{+0.71}} & 1.45\,{\fontsize{5.5}{6.5}\selectfont\textcolor{gain}{+0.16}} \\
\specialrule{0.35pt}{1pt}{1pt}
MiniCPM-V-4.0~\cite{minicpmv4} & 0.82 & 1.25 & 1.50 & 1.19 & 1.25 \\
\textbf{ShotPilot-M (ours)} & 1.13\,{\fontsize{5.5}{6.5}\selectfont\textcolor{gain}{+0.31}} & 1.87\,{\fontsize{5.5}{6.5}\selectfont\textcolor{gain}{+0.62}} & 1.89 & 1.63\,{\fontsize{5.5}{6.5}\selectfont\textcolor{gain}{+0.44}} & \underline{1.51}\,{\fontsize{5.5}{6.5}\selectfont\textcolor{gain}{+0.26}} \\
\specialrule{0.35pt}{1pt}{1pt}
InternVL3.5~\cite{ref31} & 0.88 & 1.20 & 1.37 & 1.15 & 1.29 \\
\textbf{ShotPilot-I (ours)} & 1.22\,{\fontsize{5.5}{6.5}\selectfont\textcolor{gain}{+0.34}} & \underline{1.91}\,{\fontsize{5.5}{6.5}\selectfont\textcolor{gain}{+0.71}} & 1.96 & \underline{1.70}\,{\fontsize{5.5}{6.5}\selectfont\textcolor{gain}{+0.55}} & \textbf{1.54}\,{\fontsize{5.5}{6.5}\selectfont\textcolor{gain}{+0.25}} \\
\bottomrule
\end{tabularx}
\end{table}

\noindent\textbf{AesGuide.} Every ShotPilot model exceeds its base model in Completeness and Mean (\cref{tab:supp:gpt_aesguide}).

\begin{table}[H]
\centering
\caption{Evaluation results on AesGuide corresponding to Table~4 of the main paper, judged by GPT-5.5. Mean averages the three criteria. Gains are relative to each preceding base model. Bold and underline mark the best and second-best scores.}
\label{tab:supp:gpt_aesguide}
\fontsize{7}{8.5}\selectfont
\renewcommand{\arraystretch}{1.05}
\setlength{\tabcolsep}{0.5pt}
\begin{tabularx}{\columnwidth}{@{}>{\raggedright\arraybackslash}p{72pt}|>{\hsize=1.20\hsize\linewidth=\hsize\centering\arraybackslash}X>{\hsize=1.00\hsize\linewidth=\hsize\centering\arraybackslash}X>{\hsize=0.92\hsize\linewidth=\hsize\centering\arraybackslash}X>{\hsize=0.88\hsize\linewidth=\hsize\centering\arraybackslash}X@{}}
\toprule
\multicolumn{1}{c|}{\textbf{Model}} & \textbf{Completeness} & \textbf{Preciseness} & \textbf{Relevance} & \textbf{Mean} \\
\midrule
\rowcolor{black!4}\multicolumn{5}{c}{\textbf{Aesthetic models}} \\
\specialrule{0.35pt}{1pt}{1pt}
\mbox{VENUS~\cite{ref1}} & 0.65 & 1.04 & \textbf{2.00} & 1.23 \\
\mbox{ArtiMuse~\cite{ref36}} & 0.89 & 1.06 & \underline{1.75} & 1.23 \\
\midrule
\rowcolor{black!4}\multicolumn{5}{c}{\textbf{8B models}} \\
\specialrule{0.35pt}{1pt}{1pt}
\mbox{Qwen3-VL~\cite{ref30}} & 0.98 & 1.05 & 1.23 & 1.09 \\
\mbox{\textbf{ShotPilot-Q (ours)}} & 1.31\,{\fontsize{6}{7}\selectfont\textcolor{gain}{+0.33}} & \underline{1.07}\,{\fontsize{6}{7}\selectfont\textcolor{gain}{+0.02}} & \textbf{2.00} & 1.46\,{\fontsize{6}{7}\selectfont\textcolor{gain}{+0.37}} \\
\specialrule{0.35pt}{1pt}{1pt}
\mbox{LLaVA-OneVision-2~\cite{ref33}} & 0.03 & 0.14 & 0.00 & 0.06 \\
\mbox{\textbf{ShotPilot-L (ours)}} & 1.28\,{\fontsize{6}{7}\selectfont\textcolor{gain}{+1.25}} & 1.06\,{\fontsize{6}{7}\selectfont\textcolor{gain}{+0.92}} & \textbf{2.00} & 1.45\,{\fontsize{6}{7}\selectfont\textcolor{gain}{+1.39}} \\
\specialrule{0.35pt}{1pt}{1pt}
\mbox{MiniCPM-V-4.5~\cite{ref32}} & 0.49 & 0.89 & 0.79 & 0.72 \\
\mbox{\textbf{ShotPilot-M (ours)}} & \underline{1.34}\,{\fontsize{6}{7}\selectfont\textcolor{gain}{+0.85}} & 1.06\,{\fontsize{6}{7}\selectfont\textcolor{gain}{+0.17}} & \textbf{2.00} & \underline{1.47}\,{\fontsize{6}{7}\selectfont\textcolor{gain}{+0.75}} \\
\specialrule{0.35pt}{1pt}{1pt}
\mbox{InternVL3.5~\cite{ref31}} & 0.06 & 0.51 & 0.13 & 0.23 \\
\mbox{\textbf{ShotPilot-I (ours)}} & \textbf{1.38}\,{\fontsize{6}{7}\selectfont\textcolor{gain}{+1.32}} & \textbf{1.08}\,{\fontsize{6}{7}\selectfont\textcolor{gain}{+0.57}} & \textbf{2.00} & \textbf{1.49}\,{\fontsize{6}{7}\selectfont\textcolor{gain}{+1.26}} \\
\bottomrule
\end{tabularx}
\end{table}

\noindent\textbf{Training stages.} Removing either stage lowers Direction and Mean (\cref{tab:supp:gpt_training_stages}).

\begin{table}[H]
\centering
\caption{Ablation of the two training stages on ShotPath-Bench corresponding to Table~5 of the main paper, judged by GPT-5.5. Each Stage 2 setting uses preferences constructed from guidance sampled by its starting model.}
\label{tab:supp:gpt_training_stages}
\footnotesize
\renewcommand{\arraystretch}{1.12}
\setlength{\tabcolsep}{1.5pt}
\begin{tabularx}{\columnwidth}{@{}>{\hsize=1.65\hsize\linewidth=\hsize\raggedright\arraybackslash}X|>{\hsize=0.85\hsize\linewidth=\hsize\centering\arraybackslash}X>{\hsize=0.90\hsize\linewidth=\hsize\centering\arraybackslash}X>{\hsize=1.05\hsize\linewidth=\hsize\centering\arraybackslash}X>{\hsize=0.55\hsize\linewidth=\hsize\centering\arraybackslash}X@{}}
\toprule
\textbf{Setting} & \textbf{Direction} & \textbf{Specificity} & \textbf{Actionability} & \textbf{Mean} \\
\midrule
Base & 0.96 & 1.82 & 1.99 & 1.59 \\
w/o Stage 2 & 1.12 & \textbf{1.95} & 1.99 & 1.69 \\
w/o Stage 1 & 1.15 & 1.86 & 1.97 & 1.66 \\
\rowcolor{black!7}\textbf{ShotPilot (ours)} & \textbf{1.54} & 1.88 & 1.97 & \textbf{1.80} \\
\bottomrule
\end{tabularx}
\end{table}

\noindent\textbf{Preference types.} Removing either preference type lowers Direction and Mean (\cref{tab:supp:gpt_preference_components}).

\begin{table}[H]
\centering
\caption{Ablation of correctness and coverage preferences on ShotPath-Bench corresponding to Table~6 of the main paper, judged by GPT-5.5. All variants are initialized from the same Stage 1 model.}
\label{tab:supp:gpt_preference_components}
\footnotesize
\renewcommand{\arraystretch}{1.12}
\setlength{\tabcolsep}{1.5pt}
\begin{tabularx}{\columnwidth}{@{}>{\hsize=1.65\hsize\linewidth=\hsize\raggedright\arraybackslash}X|>{\hsize=0.85\hsize\linewidth=\hsize\centering\arraybackslash}X>{\hsize=0.90\hsize\linewidth=\hsize\centering\arraybackslash}X>{\hsize=1.05\hsize\linewidth=\hsize\centering\arraybackslash}X>{\hsize=0.55\hsize\linewidth=\hsize\centering\arraybackslash}X@{}}
\toprule
\textbf{Setting} & \textbf{Direction} & \textbf{Specificity} & \textbf{Actionability} & \textbf{Mean} \\
\midrule
w/o coverage & 1.31 & \textbf{1.89} & 1.93 & 1.71 \\
w/o correctness & 1.43 & 1.87 & 1.89 & 1.73 \\
\rowcolor{black!7}\textbf{ShotPilot (ours)} & \textbf{1.54} & 1.88 & 1.97 & \textbf{1.80} \\
\bottomrule
\end{tabularx}
\end{table}

\Needspace{0.9\textheight}
\subsection{Ablation of the two training stages on ShotPath-Bench}

\noindent\textbf{Qwen3.5-397B-A17B.} The same two stages are evaluated on all four 8B and four 4B families. Stage 1 raises Direction, Specificity, and Mean in all eight settings, and Stage 2 further raises Direction and Mean (\cref{tab:supp:qwen_stages}).

\begin{table}[H]
\centering
\caption{Ablation of the two training stages on ShotPath-Bench evaluated by Qwen3.5-397B-A17B. The rows include the 8B and 4B models. Mean averages the three criteria, and gains compare consecutive stages. Bold and underline indicate the best and second-best Direction, Specificity, and Mean within each model family.}
\label{tab:supp:qwen_stages}
\fontsize{7.5}{9}\selectfont
\renewcommand{\arraystretch}{1.08}
\setlength{\tabcolsep}{1pt}
\begin{tabularx}{\columnwidth}{@{}>{\raggedright\arraybackslash}p{68pt}|>{\hsize=1.05\hsize\linewidth=\hsize\centering\arraybackslash}X>{\hsize=1.00\hsize\linewidth=\hsize\centering\arraybackslash}X>{\hsize=1.10\hsize\linewidth=\hsize\centering\arraybackslash}X>{\hsize=0.85\hsize\linewidth=\hsize\centering\arraybackslash}X@{}}
\toprule
\multicolumn{1}{c|}{\textbf{Setting}} & \textbf{Direction} & \textbf{Specificity} & \textbf{Actionability} & \textbf{Mean} \\
\midrule
\rowcolor{black!4}\multicolumn{5}{c}{\textbf{Qwen3-VL-8B}} \\
\specialrule{0.35pt}{1pt}{1pt}
Base & 0.66 & 1.63 & 2.00 & 1.43 \\
w/o Stage 2 & \underline{1.06}\,{\fontsize{6}{7}\selectfont\textcolor{gain}{+0.40}} & \underline{1.84}\,{\fontsize{6}{7}\selectfont\textcolor{gain}{+0.21}} & 2.00 & \underline{1.63}\,{\fontsize{6}{7}\selectfont\textcolor{gain}{+0.20}} \\
\textbf{ShotPilot-Q (ours)} & \textbf{1.38}\,{\fontsize{6}{7}\selectfont\textcolor{gain}{+0.32}} & \textbf{1.91}\,{\fontsize{6}{7}\selectfont\textcolor{gain}{+0.07}} & 2.00 & \textbf{1.76}\,{\fontsize{6}{7}\selectfont\textcolor{gain}{+0.13}} \\
\midrule
\rowcolor{black!4}\multicolumn{5}{c}{\textbf{LLaVA-OneVision-2-8B}} \\
\specialrule{0.35pt}{1pt}{1pt}
Base & 0.33 & 1.22 & 1.96 & 1.17 \\
w/o Stage 2 & \underline{0.95}\,{\fontsize{6}{7}\selectfont\textcolor{gain}{+0.62}} & \underline{1.82}\,{\fontsize{6}{7}\selectfont\textcolor{gain}{+0.60}} & 2.00 & \underline{1.59}\,{\fontsize{6}{7}\selectfont\textcolor{gain}{+0.42}} \\
\textbf{ShotPilot-L (ours)} & \textbf{1.36}\,{\fontsize{6}{7}\selectfont\textcolor{gain}{+0.41}} & \textbf{1.92}\,{\fontsize{6}{7}\selectfont\textcolor{gain}{+0.10}} & 2.00 & \textbf{1.76}\,{\fontsize{6}{7}\selectfont\textcolor{gain}{+0.17}} \\
\midrule
\rowcolor{black!4}\multicolumn{5}{c}{\textbf{MiniCPM-V-4.5}} \\
\specialrule{0.35pt}{1pt}{1pt}
Base & 0.74 & 1.63 & 2.00 & 1.46 \\
w/o Stage 2 & \underline{0.99}\,{\fontsize{6}{7}\selectfont\textcolor{gain}{+0.25}} & \underline{1.83}\,{\fontsize{6}{7}\selectfont\textcolor{gain}{+0.20}} & 2.00 & \underline{1.61}\,{\fontsize{6}{7}\selectfont\textcolor{gain}{+0.15}} \\
\textbf{ShotPilot-M (ours)} & \textbf{1.35}\,{\fontsize{6}{7}\selectfont\textcolor{gain}{+0.36}} & \textbf{1.93}\,{\fontsize{6}{7}\selectfont\textcolor{gain}{+0.10}} & 2.00 & \textbf{1.76}\,{\fontsize{6}{7}\selectfont\textcolor{gain}{+0.15}} \\
\midrule
\rowcolor{black!4}\multicolumn{5}{c}{\textbf{InternVL3.5-8B}} \\
\specialrule{0.35pt}{1pt}{1pt}
Base & 0.52 & 1.32 & 1.99 & 1.28 \\
w/o Stage 2 & \underline{0.85}\,{\fontsize{6}{7}\selectfont\textcolor{gain}{+0.33}} & \underline{1.70}\,{\fontsize{6}{7}\selectfont\textcolor{gain}{+0.38}} & 2.00 & \underline{1.52}\,{\fontsize{6}{7}\selectfont\textcolor{gain}{+0.24}} \\
\textbf{ShotPilot-I (ours)} & \textbf{1.33}\,{\fontsize{6}{7}\selectfont\textcolor{gain}{+0.48}} & \textbf{1.86}\,{\fontsize{6}{7}\selectfont\textcolor{gain}{+0.16}} & 2.00 & \textbf{1.73}\,{\fontsize{6}{7}\selectfont\textcolor{gain}{+0.21}} \\
\midrule
\rowcolor{black!4}\multicolumn{5}{c}{\textbf{Qwen3-VL-4B}} \\
\specialrule{0.35pt}{1pt}{1pt}
Base & 0.67 & 1.50 & 1.99 & 1.39 \\
w/o Stage 2 & \underline{0.92}\,{\fontsize{6}{7}\selectfont\textcolor{gain}{+0.25}} & \underline{1.71}\,{\fontsize{6}{7}\selectfont\textcolor{gain}{+0.21}} & 2.00 & \underline{1.54}\,{\fontsize{6}{7}\selectfont\textcolor{gain}{+0.15}} \\
\textbf{ShotPilot-Q (ours)} & \textbf{1.26}\,{\fontsize{6}{7}\selectfont\textcolor{gain}{+0.34}} & \textbf{1.84}\,{\fontsize{6}{7}\selectfont\textcolor{gain}{+0.13}} & 2.00 & \textbf{1.70}\,{\fontsize{6}{7}\selectfont\textcolor{gain}{+0.16}} \\
\midrule
\rowcolor{black!4}\multicolumn{5}{c}{\textbf{LLaVA-OneVision-1.5-4B}} \\
\specialrule{0.35pt}{1pt}{1pt}
Base & 0.19 & 1.12 & 1.95 & 1.09 \\
w/o Stage 2 & \underline{0.88}\,{\fontsize{6}{7}\selectfont\textcolor{gain}{+0.69}} & \underline{1.68}\,{\fontsize{6}{7}\selectfont\textcolor{gain}{+0.56}} & 2.00 & \underline{1.52}\,{\fontsize{6}{7}\selectfont\textcolor{gain}{+0.43}} \\
\textbf{ShotPilot-L (ours)} & \textbf{1.22}\,{\fontsize{6}{7}\selectfont\textcolor{gain}{+0.34}} & \textbf{1.78}\,{\fontsize{6}{7}\selectfont\textcolor{gain}{+0.10}} & 1.99 & \textbf{1.66}\,{\fontsize{6}{7}\selectfont\textcolor{gain}{+0.14}} \\
\midrule
\rowcolor{black!4}\multicolumn{5}{c}{\textbf{MiniCPM-V-4.0}} \\
\specialrule{0.35pt}{1pt}{1pt}
Base & 0.32 & 1.19 & 1.96 & 1.16 \\
w/o Stage 2 & \underline{0.92}\,{\fontsize{6}{7}\selectfont\textcolor{gain}{+0.60}} & \underline{1.73}\,{\fontsize{6}{7}\selectfont\textcolor{gain}{+0.54}} & 2.00 & \underline{1.55}\,{\fontsize{6}{7}\selectfont\textcolor{gain}{+0.39}} \\
\textbf{ShotPilot-M (ours)} & \textbf{1.13}\,{\fontsize{6}{7}\selectfont\textcolor{gain}{+0.21}} & \textbf{1.79}\,{\fontsize{6}{7}\selectfont\textcolor{gain}{+0.06}} & 2.00 & \textbf{1.64}\,{\fontsize{6}{7}\selectfont\textcolor{gain}{+0.09}} \\
\midrule
\rowcolor{black!4}\multicolumn{5}{c}{\textbf{InternVL3.5-4B}} \\
\specialrule{0.35pt}{1pt}{1pt}
Base & 0.23 & 1.15 & 1.96 & 1.11 \\
w/o Stage 2 & \underline{0.97}\,{\fontsize{6}{7}\selectfont\textcolor{gain}{+0.74}} & \underline{1.74}\,{\fontsize{6}{7}\selectfont\textcolor{gain}{+0.59}} & 1.99 & \underline{1.56}\,{\fontsize{6}{7}\selectfont\textcolor{gain}{+0.45}} \\
\textbf{ShotPilot-I (ours)} & \textbf{1.32}\,{\fontsize{6}{7}\selectfont\textcolor{gain}{+0.35}} & \textbf{1.83}\,{\fontsize{6}{7}\selectfont\textcolor{gain}{+0.09}} & 2.00 & \textbf{1.72}\,{\fontsize{6}{7}\selectfont\textcolor{gain}{+0.16}} \\
\bottomrule
\end{tabularx}
\end{table}

\Needspace{0.88\textheight}
\noindent\textbf{GPT-5.5.} The full model obtains the highest Direction and Mean in each family. Stage 1 lowers Direction for MiniCPM-V-4.5 and InternVL3.5-8B (\cref{tab:supp:gpt_stages}).

\begin{table}[H]
\centering
\caption{Ablation of the two training stages on ShotPath-Bench evaluated by GPT-5.5. The rows match the Qwen3.5-397B-A17B table above. All models use the same image pairs. Mean averages the three criteria. Bold highlights the best scores within each model family.}
\label{tab:supp:gpt_stages}
\fontsize{7.5}{9}\selectfont
\renewcommand{\arraystretch}{1.08}
\setlength{\tabcolsep}{1.5pt}
\begin{tabularx}{\columnwidth}{@{}>{\raggedright\arraybackslash}p{78pt}|>{\hsize=0.95\hsize\linewidth=\hsize\centering\arraybackslash}X>{\hsize=1.05\hsize\linewidth=\hsize\centering\arraybackslash}X>{\hsize=1.20\hsize\linewidth=\hsize\centering\arraybackslash}X>{\hsize=0.80\hsize\linewidth=\hsize\centering\arraybackslash}X@{}}
\toprule
\multicolumn{1}{c|}{\textbf{Setting}} & \textbf{Direction} & \textbf{Specificity} & \textbf{Actionability} & \textbf{Mean} \\
\midrule
\rowcolor{black!4}\multicolumn{5}{c}{\textbf{Qwen3-VL-8B}} \\
\specialrule{0.35pt}{1pt}{1pt}
Base & 0.96 & 1.82 & 1.99 & 1.59 \\
w/o Stage 2 & 1.12 & \textbf{1.95} & \textbf{1.99} & 1.69 \\
\textbf{ShotPilot-Q (ours)} & \textbf{1.54} & 1.88 & 1.97 & \textbf{1.80} \\
\midrule
\rowcolor{black!4}\multicolumn{5}{c}{\textbf{LLaVA-OneVision-2-8B}} \\
\specialrule{0.35pt}{1pt}{1pt}
Base & 0.68 & 1.31 & 1.65 & 1.21 \\
w/o Stage 2 & 0.89 & \textbf{1.98} & \textbf{2.00} & 1.62 \\
\textbf{ShotPilot-L (ours)} & \textbf{1.31} & 1.90 & 1.95 & \textbf{1.72} \\
\midrule
\rowcolor{black!4}\multicolumn{5}{c}{\textbf{MiniCPM-V-4.5}} \\
\specialrule{0.35pt}{1pt}{1pt}
Base & 0.97 & 1.74 & 1.87 & 1.53 \\
w/o Stage 2 & 0.93 & \textbf{1.98} & \textbf{1.98} & 1.63 \\
\textbf{ShotPilot-M (ours)} & \textbf{1.28} & 1.94 & 1.96 & \textbf{1.73} \\
\midrule
\rowcolor{black!4}\multicolumn{5}{c}{\textbf{InternVL3.5-8B}} \\
\specialrule{0.35pt}{1pt}{1pt}
Base & 0.98 & 1.37 & 1.65 & 1.33 \\
w/o Stage 2 & 0.88 & \textbf{1.94} & \textbf{2.00} & 1.61 \\
\textbf{ShotPilot-I (ours)} & \textbf{1.28} & 1.86 & 1.91 & \textbf{1.68} \\
\midrule
\rowcolor{black!4}\multicolumn{5}{c}{\textbf{Qwen3-VL-4B}} \\
\specialrule{0.35pt}{1pt}{1pt}
Base & 0.85 & 1.54 & 1.87 & 1.42 \\
w/o Stage 2 & 0.87 & \textbf{1.97} & \textbf{1.99} & 1.61 \\
\textbf{ShotPilot-Q (ours)} & \textbf{1.28} & 1.90 & 1.92 & \textbf{1.70} \\
\midrule
\rowcolor{black!4}\multicolumn{5}{c}{\textbf{LLaVA-OneVision-1.5-4B}} \\
\specialrule{0.35pt}{1pt}{1pt}
Base & 0.29 & 1.18 & 1.62 & 1.03 \\
w/o Stage 2 & 0.55 & 1.77 & 1.86 & 1.39 \\
\textbf{ShotPilot-L (ours)} & \textbf{1.30} & \textbf{1.94} & \textbf{1.99} & \textbf{1.74} \\
\midrule
\rowcolor{black!4}\multicolumn{5}{c}{\textbf{MiniCPM-V-4.0}} \\
\specialrule{0.35pt}{1pt}{1pt}
Base & 0.82 & 1.25 & 1.50 & 1.19 \\
w/o Stage 2 & 0.87 & \textbf{1.99} & \textbf{1.99} & 1.62 \\
\textbf{ShotPilot-M (ours)} & \textbf{1.13} & 1.87 & 1.89 & \textbf{1.63} \\
\midrule
\rowcolor{black!4}\multicolumn{5}{c}{\textbf{InternVL3.5-4B}} \\
\specialrule{0.35pt}{1pt}{1pt}
Base & 0.88 & 1.20 & 1.37 & 1.15 \\
w/o Stage 2 & 0.93 & \textbf{1.98} & \textbf{1.99} & 1.63 \\
\textbf{ShotPilot-I (ours)} & \textbf{1.22} & 1.91 & 1.96 & \textbf{1.70} \\
\bottomrule
\end{tabularx}
\end{table}

\Needspace{0.62\textheight}
\subsection{Ablation of the two training stages on AesGuide}

\noindent\textbf{Qwen3.5-397B-A17B.} On AesGuide, Stage 1 raises Relevance over the base models, and Stage 2 further raises Completeness and Mean. Preciseness gains are smaller (\cref{tab:supp:aesguide1000_stages}).

\begin{table}[H]
\centering
\caption{Ablation of the two training stages on AesGuide evaluated by Qwen3.5-397B-A17B. Mean averages Completeness, Preciseness, and Relevance. Bold and underline indicate the best and second-best scores within each model family.}
\label{tab:supp:aesguide1000_stages}
\fontsize{7}{8.5}\selectfont
\renewcommand{\arraystretch}{1.05}
\setlength{\tabcolsep}{0.5pt}
\begin{tabularx}{\columnwidth}{@{}>{\raggedright\arraybackslash}p{72pt}|>{\hsize=1.20\hsize\linewidth=\hsize\centering\arraybackslash}X>{\hsize=1.00\hsize\linewidth=\hsize\centering\arraybackslash}X>{\hsize=0.92\hsize\linewidth=\hsize\centering\arraybackslash}X>{\hsize=0.88\hsize\linewidth=\hsize\centering\arraybackslash}X@{}}
\toprule
\multicolumn{1}{c|}{\textbf{Model}} & \textbf{Completeness} & \textbf{Preciseness} & \textbf{Relevance} & \textbf{Mean} \\
\midrule
\rowcolor{black!4}\multicolumn{5}{c}{\textbf{Aesthetic models}} \\
\specialrule{0.35pt}{1pt}{1pt}
VENUS & 0.76 & 1.06 & 1.96 & 1.26 \\
ArtiMuse & 0.80 & 1.04 & 1.65 & 1.16 \\
\midrule
\rowcolor{black!4}\multicolumn{5}{c}{\textbf{Qwen3-VL-8B}} \\
\specialrule{0.35pt}{1pt}{1pt}
Base & \underline{0.93} & 1.02 & 1.14 & 1.03 \\
w/o Stage 2 & 0.92 & \underline{1.05} & \textbf{2.00} & \underline{1.32} \\
\textbf{ShotPilot-Q (ours)} & \textbf{1.11} & \textbf{1.11} & \textbf{2.00} & \textbf{1.41} \\
\midrule
\rowcolor{black!4}\multicolumn{5}{c}{\textbf{LLaVA-OneVision-2-8B}} \\
\specialrule{0.35pt}{1pt}{1pt}
Base & 0.06 & 0.22 & 0.00 & 0.10 \\
w/o Stage 2 & \underline{0.86} & \underline{1.01} & \textbf{2.00} & \underline{1.29} \\
\textbf{ShotPilot-L (ours)} & \textbf{1.05} & \textbf{1.08} & \textbf{2.00} & \textbf{1.38} \\
\midrule
\rowcolor{black!4}\multicolumn{5}{c}{\textbf{MiniCPM-V-4.5}} \\
\specialrule{0.35pt}{1pt}{1pt}
Base & 0.57 & 0.80 & 0.68 & 0.68 \\
w/o Stage 2 & \underline{0.96} & \underline{1.02} & \textbf{2.00} & \underline{1.33} \\
\textbf{ShotPilot-M (ours)} & \textbf{1.15} & \textbf{1.09} & \textbf{2.00} & \textbf{1.41} \\
\midrule
\rowcolor{black!4}\multicolumn{5}{c}{\textbf{InternVL3.5-8B}} \\
\specialrule{0.35pt}{1pt}{1pt}
Base & 0.13 & 0.40 & 0.03 & 0.19 \\
w/o Stage 2 & \underline{0.92} & \underline{1.01} & \textbf{2.00} & \underline{1.31} \\
\textbf{ShotPilot-I (ours)} & \textbf{1.13} & \textbf{1.04} & \textbf{2.00} & \textbf{1.39} \\
\bottomrule
\end{tabularx}
\end{table}

\noindent\textbf{GPT-5.5.} Stage 2 again raises Completeness and Mean. Preciseness still varies by model (\cref{tab:supp:gpt_cpr}).

\begin{table}[H]
\centering
\caption{Ablation of the two training stages on AesGuide evaluated by GPT-5.5. All models use the same images. Mean averages the three criteria. Bold and underline indicate the best and second-best scores within each model family.}
\label{tab:supp:gpt_cpr}
\fontsize{7}{8.5}\selectfont
\renewcommand{\arraystretch}{1.05}
\setlength{\tabcolsep}{0.5pt}
\begin{tabularx}{\columnwidth}{@{}>{\raggedright\arraybackslash}p{72pt}|>{\hsize=1.20\hsize\linewidth=\hsize\centering\arraybackslash}X>{\hsize=1.00\hsize\linewidth=\hsize\centering\arraybackslash}X>{\hsize=0.92\hsize\linewidth=\hsize\centering\arraybackslash}X>{\hsize=0.88\hsize\linewidth=\hsize\centering\arraybackslash}X@{}}
\toprule
\multicolumn{1}{c|}{\textbf{Model}} & \textbf{Completeness} & \textbf{Preciseness} & \textbf{Relevance} & \textbf{Mean} \\
\midrule
\rowcolor{black!4}\multicolumn{5}{c}{\textbf{Aesthetic models}} \\
\specialrule{0.35pt}{1pt}{1pt}
VENUS & 0.65 & 1.04 & 2.00 & 1.23 \\
ArtiMuse & 0.89 & 1.06 & 1.75 & 1.23 \\
\midrule
\rowcolor{black!4}\multicolumn{5}{c}{\textbf{Qwen3-VL-8B}} \\
\specialrule{0.35pt}{1pt}{1pt}
Base & 0.98 & \underline{1.05} & 1.23 & 1.09 \\
w/o Stage 2 & \underline{1.10} & 1.02 & \textbf{2.00} & \underline{1.37} \\
\textbf{ShotPilot-Q (ours)} & \textbf{1.31} & \textbf{1.07} & \textbf{2.00} & \textbf{1.46} \\
\midrule
\rowcolor{black!4}\multicolumn{5}{c}{\textbf{LLaVA-OneVision-2-8B}} \\
\specialrule{0.35pt}{1pt}{1pt}
Base & 0.03 & 0.14 & 0.00 & 0.06 \\
w/o Stage 2 & \underline{0.94} & \underline{0.97} & \underline{1.14} & \underline{1.02} \\
\textbf{ShotPilot-L (ours)} & \textbf{1.28} & \textbf{1.06} & \textbf{2.00} & \textbf{1.45} \\
\midrule
\rowcolor{black!4}\multicolumn{5}{c}{\textbf{MiniCPM-V-4.5}} \\
\specialrule{0.35pt}{1pt}{1pt}
Base & 0.49 & 0.89 & 0.79 & 0.72 \\
w/o Stage 2 & \underline{1.26} & \underline{1.02} & \underline{0.98} & \underline{1.09} \\
\textbf{ShotPilot-M (ours)} & \textbf{1.34} & \textbf{1.06} & \textbf{2.00} & \textbf{1.47} \\
\midrule
\rowcolor{black!4}\multicolumn{5}{c}{\textbf{InternVL3.5-8B}} \\
\specialrule{0.35pt}{1pt}{1pt}
Base & 0.06 & 0.51 & 0.13 & 0.23 \\
w/o Stage 2 & \underline{0.85} & \underline{0.99} & \underline{1.04} & \underline{0.96} \\
\textbf{ShotPilot-I (ours)} & \textbf{1.38} & \textbf{1.08} & \textbf{2.00} & \textbf{1.49} \\
\bottomrule
\end{tabularx}
\end{table}

\setlength{\intextsep}{3pt plus 1pt minus 1pt}
\setlength{\abovecaptionskip}{2pt}
\setlength{\belowcaptionskip}{0pt}

\subsection{Comparison with general MLLMs}

\noindent\textbf{Comparison with proprietary MLLMs.} \cref{tab:supp:frontier_mllms} compares 8B ShotPilot-Q with representative proprietary MLLMs and Qwen3.5-397B-A17B under both judges. ShotPilot-Q obtains the highest Direction and the highest Mean under GPT-5.5, and Qwen3.5-397B-A17B remains below it under both judges. On multi-aspect outputs, Qwen3.5-397B-A17B behaves almost binarily on Direction, typically awarding full credit once visible changes are covered and rarely using the intermediate score. By contrast, GPT-5.5 evaluates whole-response consistency and frequently downgrades proprietary models' free-form checklists to partial credit when additional prescriptive suggestions conflict with the after image, whereas PGPC-trained ShotPilot-Q incurs fewer such contradictions. ShotPilot-Q therefore leads under GPT-5.5 while remaining behind the leading proprietary models under Qwen3.5-397B-A17B.

\begin{table}[H]
\centering
\caption{Comparison with proprietary MLLMs and Qwen3.5-397B-A17B on ShotPath-Bench. The upper block is judged by Qwen3.5-397B-A17B and the lower block by GPT-5.5. Mean averages the three criteria. Bold and underline indicate the best and second-best Direction and Mean for each judge.}
\label{tab:supp:frontier_mllms}
\fontsize{7.5}{9}\selectfont
\renewcommand{\arraystretch}{1.08}
\setlength{\tabcolsep}{1pt}
\begin{tabularx}{\columnwidth}{@{}>{\raggedright\arraybackslash}p{87pt}|>{\hsize=.95\hsize\linewidth=\hsize\centering\arraybackslash}X>{\hsize=1.05\hsize\linewidth=\hsize\centering\arraybackslash}X>{\hsize=1.20\hsize\linewidth=\hsize\centering\arraybackslash}X>{\hsize=.80\hsize\linewidth=\hsize\centering\arraybackslash}X@{}}
\toprule
\multicolumn{5}{c}{\textbf{Qwen3.5-397B-A17B}} \\
\midrule
\textbf{Model} & \textbf{Direction} & \textbf{Specificity} & \textbf{Actionability} & \textbf{Mean} \\
\midrule
Kimi-k3 & \textbf{1.77} & 1.94 & 2.00 & \underline{1.90} \\
GPT-5.5~\cite{gpt55} & \underline{1.76} & 1.98 & 2.00 & \textbf{1.91} \\
Gemini-3.8-Flash & 1.58 & 1.92 & 1.96 & 1.82 \\
GLM-5.3-Flash & 1.56 & 1.91 & 2.00 & 1.82 \\
Qwen3.7-Plus & 1.30 & 1.84 & 2.00 & 1.71 \\
Qwen3.5-397B-A17B~\cite{qwen35a17b} & 1.28 & 1.93 & 2.00 & 1.73 \\
\rowcolor{black!7}\textbf{ShotPilot-Q (ours)} & 1.38 & 1.91 & 2.00 & 1.76 \\
\midrule
\multicolumn{5}{c}{\textbf{GPT-5.5}} \\
\midrule
\textbf{Model} & \textbf{Direction} & \textbf{Specificity} & \textbf{Actionability} & \textbf{Mean} \\
\midrule
Kimi-k3 & \underline{1.33} & 2.00 & 2.00 & \underline{1.78} \\
GPT-5.5~\cite{gpt55} & 1.32 & 2.00 & 2.00 & 1.77 \\
Gemini-3.8-Flash & 1.25 & 2.00 & 2.00 & 1.75 \\
GLM-5.3-Flash & 1.15 & 1.98 & 2.00 & 1.71 \\
Qwen3.7-Plus & 1.25 & 1.99 & 2.00 & 1.75 \\
Qwen3.5-397B-A17B~\cite{qwen35a17b} & 1.10 & 1.86 & 2.00 & 1.65 \\
\rowcolor{black!7}\textbf{ShotPilot-Q (ours)} & \textbf{1.54} & 1.88 & 1.97 & \textbf{1.80} \\
\bottomrule
\end{tabularx}
\end{table}

\subsection{Additional component ablations}

\noindent\textbf{Effect of the after image.} PGPC verifies candidate guidance against the before-after image pair, as in Section~4. Omitting the after image, while keeping the same Qwen3-VL-8B Stage 1 model, the same candidate guidance, and the same DPO hyperparameters, lowers Direction below the Stage 1 starting point and stalls AesGuide Mean (\cref{tab:supp:ablation_after_image}). Pair-grounded preferences raise both benchmarks. In \cref{tab:supp:ablation_after_image,tab:supp:ablation_chosen_sft}, Direction, Specificity, and Actionability are evaluated on ShotPath-Bench, and AesGuide Mean averages Completeness, Preciseness, and Relevance on AesGuide.

\begin{table}[H]
\centering
\caption{Effect of the after image in PGPC with Qwen3-VL-8B. Direction, Specificity, and Actionability are on ShotPath-Bench. AesGuide Mean averages Completeness, Preciseness, and Relevance.}
\label{tab:supp:ablation_after_image}
\fontsize{7.5}{9}\selectfont
\renewcommand{\arraystretch}{1.15}
\setlength{\tabcolsep}{1.2pt}
\begin{tabularx}{\columnwidth}{@{}>{\hsize=1.40\hsize\linewidth=\hsize\raggedright\arraybackslash}X|>{\hsize=0.80\hsize\linewidth=\hsize\centering\arraybackslash}X>{\hsize=0.85\hsize\linewidth=\hsize\centering\arraybackslash}X>{\hsize=0.95\hsize\linewidth=\hsize\centering\arraybackslash}X>{\hsize=1.00\hsize\linewidth=\hsize\centering\arraybackslash}X@{}}
\toprule
\textbf{Setting} & \textbf{Direction} & \textbf{Specificity} & \textbf{Actionability} & \textbf{AesGuide Mean} \\
\midrule
w/o Stage 2 & 1.06 & 1.84 & 2.00 & 1.32 \\
Before-only PGPC & 0.68 & 1.73 & 2.00 & 1.31 \\
\rowcolor{black!7}\textbf{ShotPilot (ours)} & \textbf{1.38} & \textbf{1.91} & 2.00 & \textbf{1.41} \\
\bottomrule
\end{tabularx}
\end{table}

\noindent\textbf{Effect of rejected guidance.} Stage 2 applies DPO to chosen and rejected guidance. Training on the chosen guidance alone, from the same Stage 1 model and with the SFT loss, lowers Direction, Specificity, Actionability, and AesGuide Mean relative to the Stage 1 starting point (\cref{tab:supp:ablation_chosen_sft}). DPO raises Direction, Specificity, and AesGuide Mean while preserving Actionability. The gain requires the rejected guidance.

\begin{table}[H]
\centering
\caption{Comparison of DPO and supervised fine-tuning on chosen guidance with Qwen3-VL-8B. Direction, Specificity, and Actionability are on ShotPath-Bench. AesGuide Mean averages Completeness, Preciseness, and Relevance.}
\label{tab:supp:ablation_chosen_sft}
\fontsize{7.5}{9}\selectfont
\renewcommand{\arraystretch}{1.15}
\setlength{\tabcolsep}{1.2pt}
\begin{tabularx}{\columnwidth}{@{}>{\hsize=1.40\hsize\linewidth=\hsize\raggedright\arraybackslash}X|>{\hsize=0.80\hsize\linewidth=\hsize\centering\arraybackslash}X>{\hsize=0.85\hsize\linewidth=\hsize\centering\arraybackslash}X>{\hsize=0.95\hsize\linewidth=\hsize\centering\arraybackslash}X>{\hsize=1.00\hsize\linewidth=\hsize\centering\arraybackslash}X@{}}
\toprule
\textbf{Setting} & \textbf{Direction} & \textbf{Specificity} & \textbf{Actionability} & \textbf{AesGuide Mean} \\
\midrule
w/o Stage 2 & 1.06 & 1.84 & 2.00 & 1.32 \\
Chosen-only SFT & 0.78 & 1.47 & 1.48 & 0.63 \\
\rowcolor{black!7}\textbf{ShotPilot (ours)} & \textbf{1.38} & \textbf{1.91} & 2.00 & \textbf{1.41} \\
\bottomrule
\end{tabularx}
\end{table}

\noindent\textbf{Effect of preference type on AesGuide.} Both preference types start from the same Stage 1 model. Correctness alone raises Preciseness and lowers Completeness, and coverage alone raises Completeness without raising Preciseness (\cref{tab:supp:aesguide_pref_ablation}). Using both reaches the highest Mean. Correctness maintains directional consistency, and coverage preserves the key changes, as in the main paper. The two types remain complementary when the reference is expert text.

\begin{table}[H]
\centering
\caption{Effect of correctness and coverage preferences on AesGuide. All variants start from the same Stage 1 model. Mean averages Completeness, Preciseness, and Relevance.}
\label{tab:supp:aesguide_pref_ablation}
\fontsize{7.5}{9}\selectfont
\renewcommand{\arraystretch}{1.15}
\setlength{\tabcolsep}{1pt}
\begin{tabularx}{\columnwidth}{@{}>{\raggedright\arraybackslash}p{74pt}|>{\hsize=1.23\hsize\linewidth=\hsize\centering\arraybackslash}X>{\hsize=1.01\hsize\linewidth=\hsize\centering\arraybackslash}X>{\hsize=0.91\hsize\linewidth=\hsize\centering\arraybackslash}X>{\hsize=0.85\hsize\linewidth=\hsize\centering\arraybackslash}X@{}}
\toprule
\textbf{Setting} & \textbf{Completeness} & \textbf{Preciseness} & \textbf{Relevance} & \textbf{Mean} \\
\midrule
w/o Stage 2 & 0.92 & 1.05 & \textbf{2.00} & 1.32 \\
w/o coverage & 0.84 & 1.10 & \textbf{2.00} & 1.31 \\
w/o correctness & 1.06 & 1.05 & \textbf{2.00} & 1.37 \\
\rowcolor{black!7}\textbf{ShotPilot (ours)} & \textbf{1.11} & \textbf{1.11} & \textbf{2.00} & \textbf{1.41} \\
\bottomrule
\end{tabularx}
\end{table}

\noindent\textbf{Effect of full-parameter training.} The main results use rank-32 LoRA. Full-parameter fine-tuning of Qwen3-VL-8B shows the same Stage 2 gains in Direction, Specificity, and Mean (\cref{tab:supp:full_training}). The gains are not specific to LoRA.

\begin{table}[H]
\centering
\captionsetup{margin=16pt}
\caption{Full-parameter ablation of the training stages for Qwen3-VL-8B on ShotPath-Bench. Mean averages the three criteria.}
\label{tab:supp:full_training}
\fontsize{8}{9.5}\selectfont
\renewcommand{\arraystretch}{1.15}
\setlength{\tabcolsep}{1.6pt}
\begin{tabularx}{\columnwidth}{@{}>{\hsize=1.65\hsize\linewidth=\hsize\raggedright\arraybackslash}X|>{\hsize=0.85\hsize\linewidth=\hsize\centering\arraybackslash}X>{\hsize=0.90\hsize\linewidth=\hsize\centering\arraybackslash}X>{\hsize=1.05\hsize\linewidth=\hsize\centering\arraybackslash}X>{\hsize=0.55\hsize\linewidth=\hsize\centering\arraybackslash}X@{}}
\toprule
\textbf{Setting} & \textbf{Direction} & \textbf{Specificity} & \textbf{Actionability} & \textbf{Mean} \\
\midrule
w/o Stage 2 & 1.11 & 1.82 & 2.00 & 1.64 \\
\rowcolor{black!7}\textbf{ShotPilot (ours)} & \textbf{1.38} & \textbf{1.88} & 2.00 & \textbf{1.75} \\
\bottomrule
\end{tabularx}
\end{table}

\setlength{\intextsep}{8pt plus 2pt minus 2pt}
\setlength{\abovecaptionskip}{6pt}
\setlength{\belowcaptionskip}{2pt}

\FloatBarrier
\section{Failure cases and evaluation scope}
\label{app:qualitative}

Complementing the quantitative results in \cref{app:results}, this section presents four ShotPilot-Q failure cases on ShotPath-Bench, covering portrait, landscape, and street pairs, and states the limitation of evaluating against one recorded outcome.

\subsection{Failure cases}
\label{app:failure_cases}

\begin{figure}[H]
\centering
\scriptsize
\setlength{\tabcolsep}{1pt}
\newcommand{\failimg}[1]{\includegraphics[width=1.52cm]{#1}}
\newcommand{\failcell}[3]{%
  \begin{minipage}[t]{0.49\columnwidth}
    \centering
    \parbox[t][2.2\baselineskip][t]{\linewidth}{\centering\textbf{#1}}\\[1pt]
    \begin{tabular}{@{}c@{\hspace{1.5pt}}c@{}}
      \failimg{#2} & \failimg{#3} \\
      Before & After
    \end{tabular}
  \end{minipage}%
}
\failcell{1. Exposure}{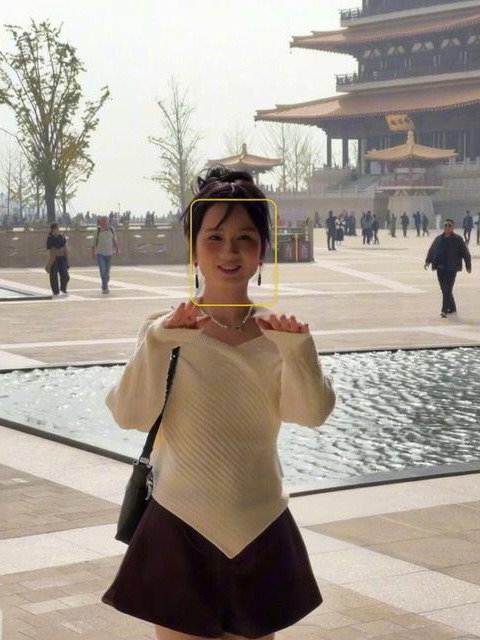}{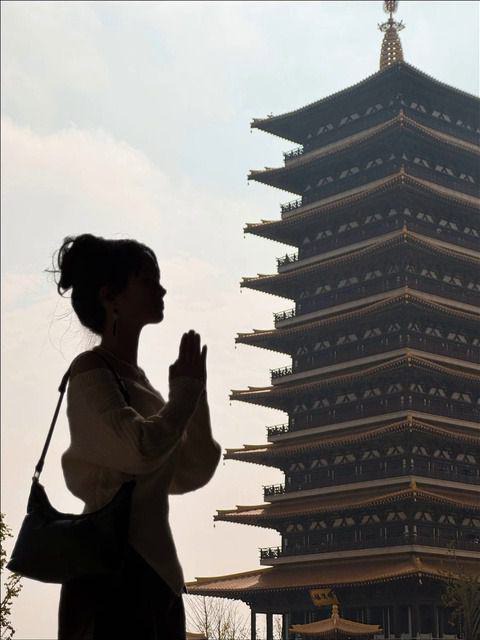}\hfill
\failcell{2. Framing}{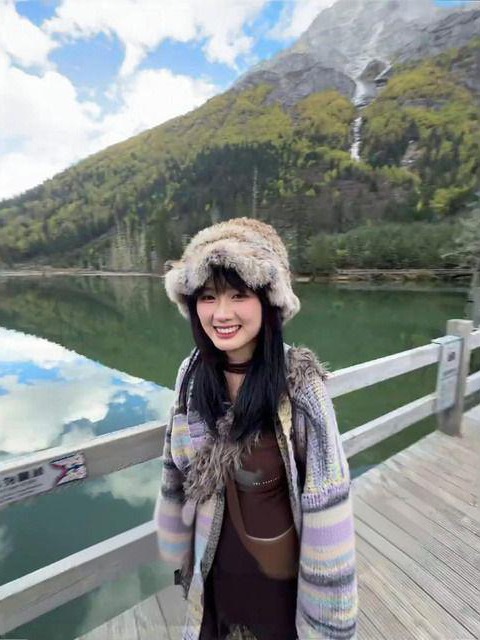}{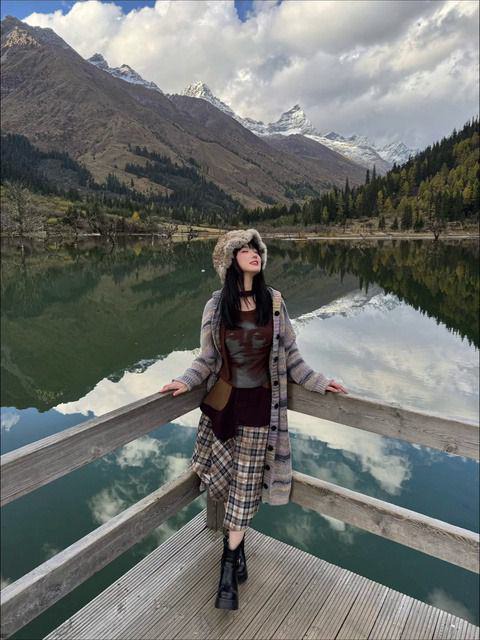}\\[2pt]
\failcell{3. Camera position}{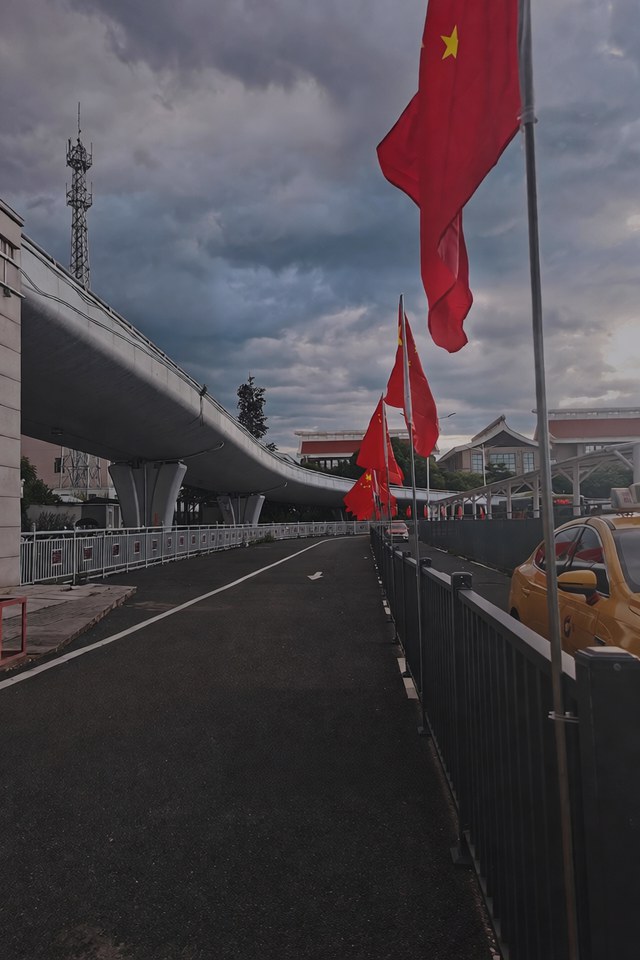}{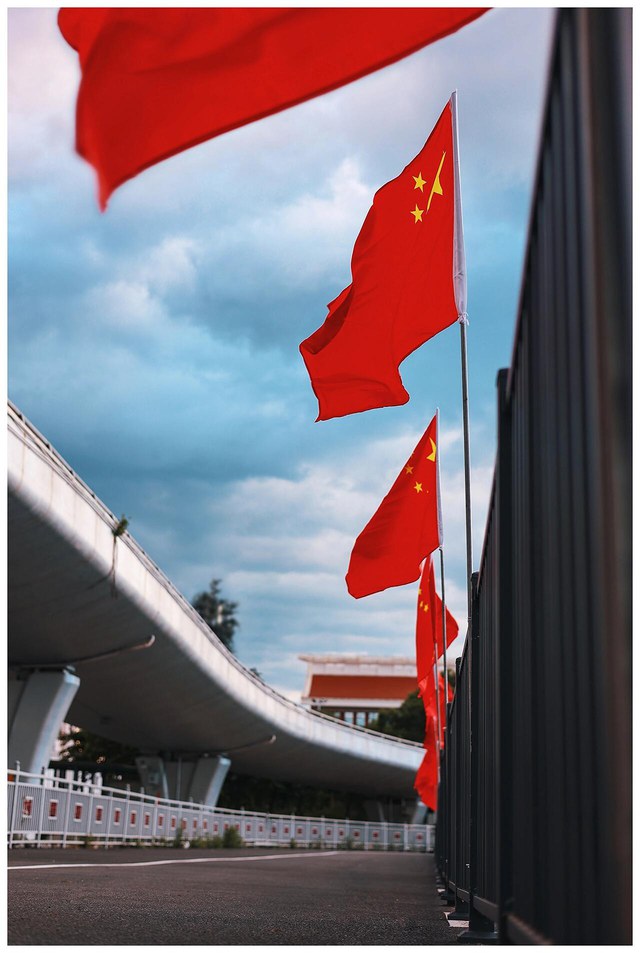}\hfill
\failcell{4. Subject}{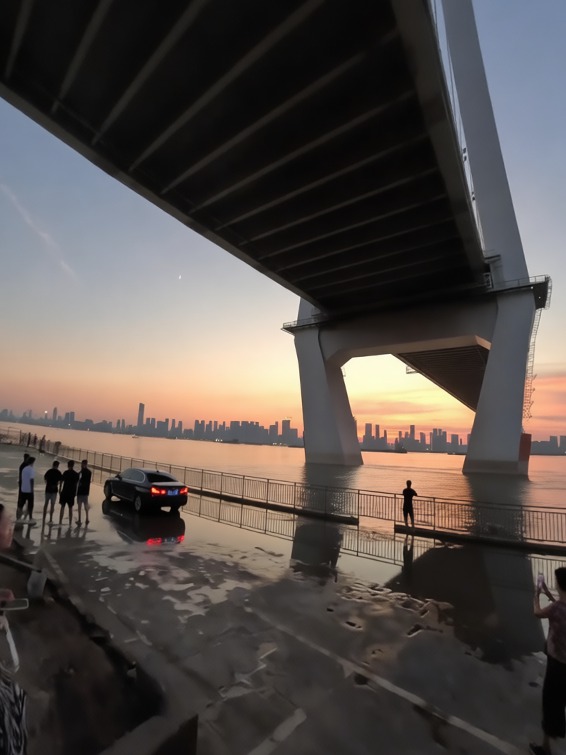}{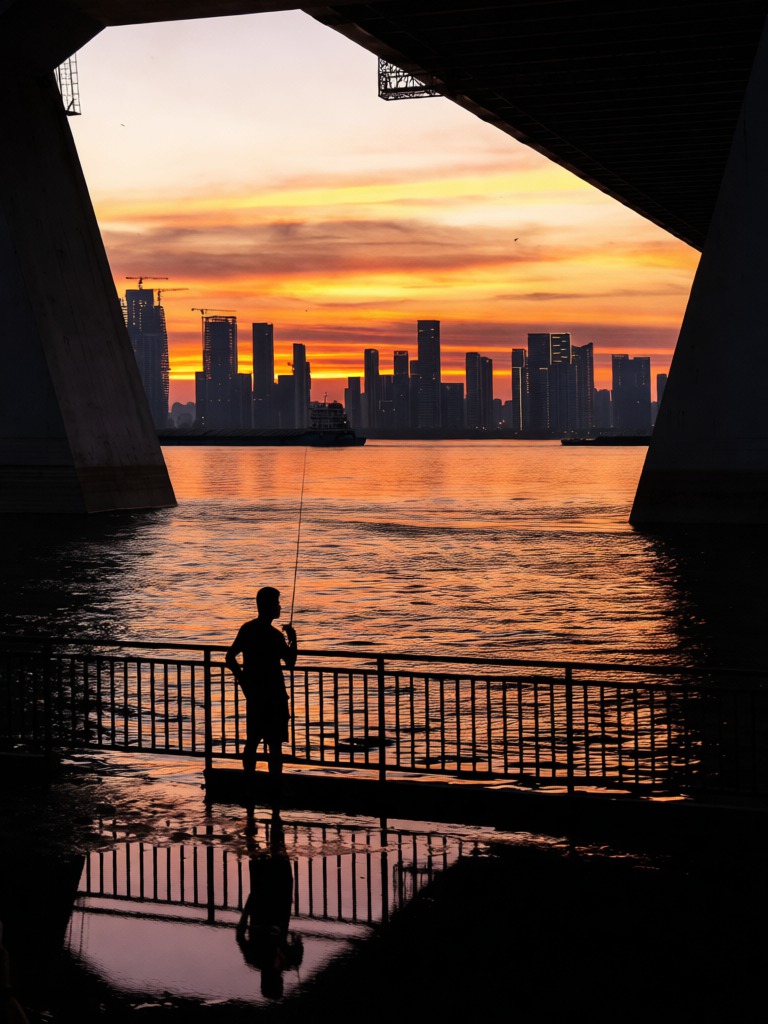}
\caption{Four ShotPilot-Q failures on ShotPath-Bench. Each case receives Direction $= 0$. The paragraphs below state the advised action and the change recorded in the after image.}
\label{fig:supp:failure_cases}
\end{figure}

\vspace{3pt}
\noindent\textbf{Representative failure cases.} \cref{fig:supp:failure_cases} shows four ShotPath-Bench pairs on which ShotPilot-Q receives Direction $= 0$. \cref{tab:supp:fail_quote} quotes one original span from each output. In each case that span names an action that conflicts with the change in the after image.

\noindent\textbf{Case 1, exposure.} The quoted span says to darken the exposure slightly and add depth to the face. The after image leaves the face as a backlit silhouette against the pagoda.

\noindent\textbf{Case 2, framing.} The quoted span says to crop tighter and center the subject. The after image steps back to a wider view that includes her full figure, the railing, and the snow peaks.

\noindent\textbf{Case 3, camera position.} The quoted span says to raise the camera to eye level. The after image is taken from lower, looking up at the flags.

\noindent\textbf{Case 4, subject.} The quoted span says to center the car. The after image removes the car and frames a silhouetted fisherman against the skyline.

\begin{table}[H]
\centering
\caption{Original ShotPilot-Q spans for the four Direction $= 0$ cases in \cref{fig:supp:failure_cases}.}
\label{tab:supp:fail_quote}
\scriptsize
\renewcommand{\arraystretch}{1.08}
\begin{tabularx}{\columnwidth}{@{}>{\raggedright\arraybackslash}p{0.18\columnwidth}|>{\raggedright\arraybackslash}X@{}}
\toprule
\textbf{Case} & \textbf{ShotPilot-Q output} \\
\midrule
1. Exposure \newline Direction $= 0$ &
Evidence: The sky is bright white with no detail, and the subject's face is evenly lit but lacks contrast against the background.\par
Problem: The high-key lighting results in a flat appearance and loss of detail in the highlights.\par
Action: Increase contrast and darken the exposure slightly to recover highlight detail in the sky and add depth to the face. \\
\midrule
2. Framing \newline Direction $= 0$ &
Evidence: The subject is positioned in the lower center of the frame, with a large amount of empty sky and mountain slope above her head.\par
Problem: The composition places the subject too low, creating an unbalanced distribution of negative space.\par
Action: Crop tighter or reframe to center the subject vertically and reduce the excessive sky area. \\
\midrule
3. Camera position \newline Direction $= 0$ &
Evidence: The camera is positioned low to the ground, looking up at the flags and the underside of the overpass.\par
Problem: The low angle emphasizes the dark foreground pavement and compresses the sky relative to the flags.\par
Action: Raise the camera height to a more eye-level position to balance the foreground and background elements. \\
\midrule
4. Subject \newline Direction $= 0$ &
Evidence: The bottom third of the image is occupied by a dark, textured concrete embankment with partial figures, while the top edge cuts off the upper structure of the bridge.\par
Problem: The composition includes a cluttered foreground that distracts from the main subjects (car, bridge, skyline).\par
Action: Crop tighter to remove the bottom foreground and center the car and bridge arch. \\
\bottomrule
\end{tabularx}
\end{table}

\subsection{Limitations}
The same scene can support several valid photographic adjustments and improved outcomes. A photographer may emphasize a different subject, choose another viewpoint, or pursue a different visual style. Each before-after pair records one of these outcomes, and our evaluation assesses guidance in relation to that outcome. Similarly, guidance coverage refers to the key adjustments in the example's annotations, rather than every possible improvement to the scene. Extending the benchmark to include multiple outcomes and user preferences for each scene would allow a broader evaluation of this diversity.

\end{document}